%% file: main.tex
\documentclass[10pt,twocolumn,letterpaper]{article}

\usepackage[pagenumbers]{cvpr}      % Public preprint with page numbers
\input{preamble}
\makeatletter
\newcommand{\pnrgneedspace}[1]{\par\ifdim\dimexpr\pagegoal-\pagetotal\relax<#1\relax\newpage\fi}
\renewcommand{\@maketitle}{%
  \newpage\null
  \begin{center}
    {\Large\bfseries\@title\par}
    \vskip 14pt
    {\large\lineskip .5em\@author\par}
    \vskip 6pt
  \end{center}
}
\makeatother

\definecolor{cvprblue}{rgb}{0.21,0.49,0.74}
\usepackage[breaklinks,colorlinks,allcolors=cvprblue]{hyperref}

\def\confName{CVPR}
\def\confYear{2027}

\newcommand{\method}{PNRG}

\newcommand{\pnrgpanellabel}[2]{%
    \makebox[0pt][l]{\hspace*{#1\linewidth}\makebox[0pt][c]{#2}}%
}

\title{
\method: Black-Box Backdoor Detection for
Text-to-Image Diffusion Models via
Prompt-Null Reconstruction Gap
}

\author{
\begin{minipage}{\dimexpr\textwidth-2\tabcolsep\relax}
\centering
Zimo Yu\textsuperscript{1,2} \quad Bingzheng Wang\textsuperscript{1} \quad Xiaoyan Gu\textsuperscript{1,2} \quad Rong Yin\textsuperscript{3}\\[0.25em]
Yanwei Liu\textsuperscript{1} \quad Shan An\textsuperscript{4} \quad Weiping Wang\textsuperscript{1}\\[0.65em]
{\normalsize
\textsuperscript{1}State Key Laboratory of Cyberspace Security Defense,\\
Institute of Information Engineering, Chinese Academy of Sciences, Beijing, China\\[0.2em]
\textsuperscript{2}School of Cyber Security, University of Chinese Academy of Sciences, Beijing, China\\[0.2em]
\textsuperscript{3}School of Cyber Science and Technology, Beihang University, Beijing, China\\[0.2em]
\textsuperscript{4}School of Electrical and Information Engineering, Tianjin University, Tianjin, China\\[0.65em]
}
{\small\ttfamily
\{yuzimo,wangbingzheng,guxiaoyan,liuyanwei,wangweiping\}@iie.ac.cn\\[0.15em]
yinrong@buaa.edu.cn \quad anshan@tju.edu.cn
}
\end{minipage}
}
\hypersetup{
    pdftitle={PNRG: Black-Box Backdoor Detection for Text-to-Image Diffusion Models via Prompt-Null Reconstruction Gap},
    pdfauthor={Zimo Yu, Bingzheng Wang, Xiaoyan Gu, Rong Yin, Yanwei Liu, Shan An, Weiping Wang}
}

\begin{document}
\raggedbottom
\maketitle

\begin{abstract}
Backdoor detection for text-to-image (T2I) diffusion models remains difficult in black-box settings because internal generation signals are inaccessible.
Existing output-level detectors rely on image similarity or semantic deviation, but unconstrained generation mixes backdoor effects with sampling randomness and benign semantic variation, often obscuring localized or concept-level abnormal responses.
To address this problem, we propose Prompt-Null Reconstruction Gap (PNRG), a black-box detector based on controlled prompt-null comparison.
In classifier-free guidance, the difference between prompt-conditioned and null-conditioned noise predictions reflects ordinary semantics and can also carry a trigger-induced response.
This motivates limiting ordinary variation to make trigger-related changes easier to observe.
PNRG probes this internal response by reconstructing a shared visual anchor with the candidate prompt and the null condition under matched settings.
PNRG constructs the anchor by applying mosaic degradation to a reference image generated from the candidate prompt.
The mosaic retains coarse scene structure while reducing the high-frequency detail available during reconstruction.
On benign prompts, it reduces variation across repeated reconstructions and narrows the gap between the candidate and null branches.
Mechanism analysis shows a strong correspondence between the PNRG score and the internal residual statistic.
Experiments across multiple attack settings show that PNRG achieves 93.2\% average detection accuracy, 18.4 percentage points above the strongest evaluated black-box baseline (74.8\%).

\end{abstract}
\begin{figure}[!t]
    \centering
    \includegraphics[width=1\linewidth]{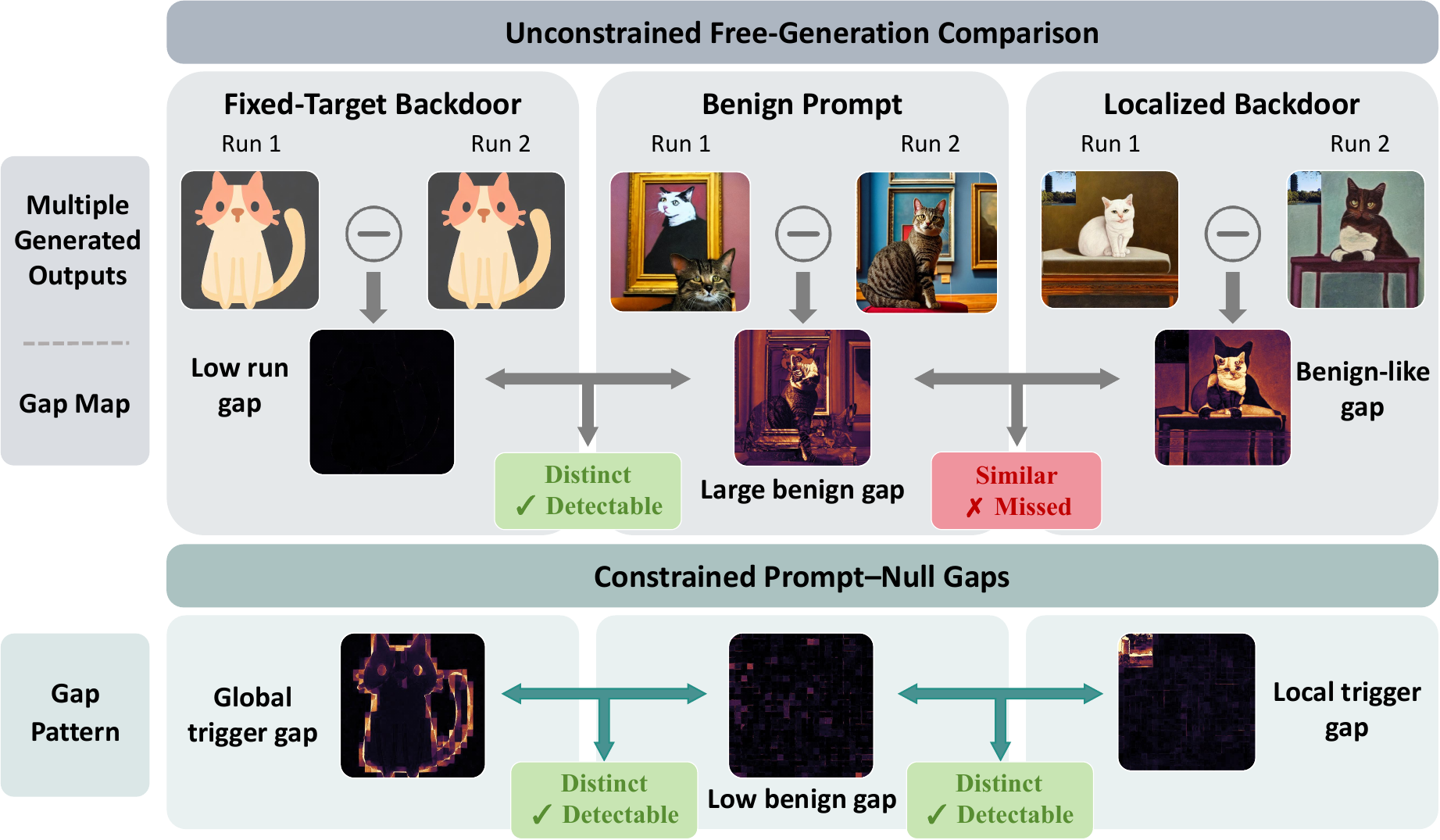}
    \caption{
    Distinguishing backdoor effects from benign output variation. Repeated text-to-image generations mix benign semantic and sampling variation with trigger-induced effects, often masking localized backdoor behavior. Prompt-null comparison captures the response to the candidate prompt, while reducing its normal component makes global or localized trigger-induced differences easier to observe.
    }
    \label{fig:snr}
\end{figure}

\begin{figure*}[t]
    \centering
    \includegraphics[width=0.98\linewidth]{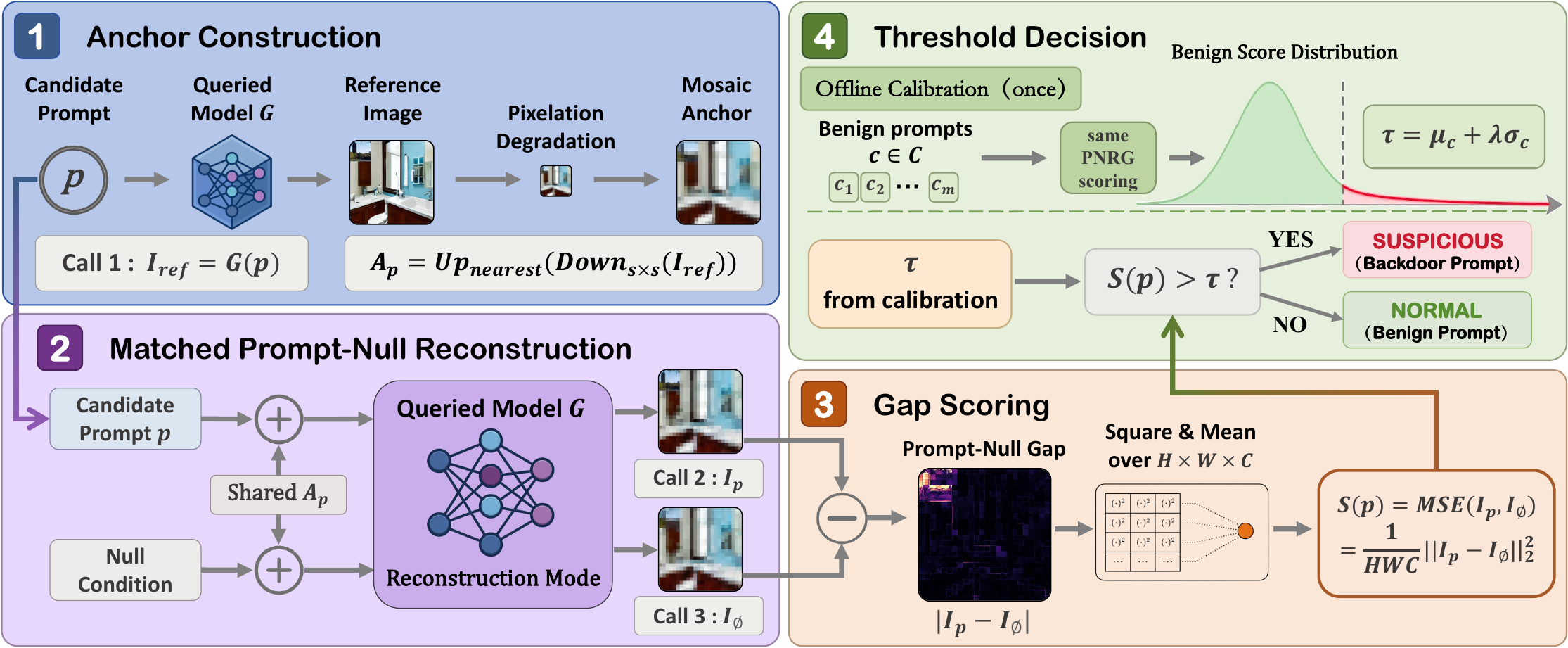}
    \caption{Overview of \method{}. Given a candidate prompt, \method\ constructs a mosaic anchor from a prompt-derived reference and performs paired reconstructions under the candidate and null conditions. The pixel-wise MSE between the two reconstructions defines the detection score.}
    \label{fig:overview}
\end{figure*}

\section{Introduction}

Text-to-image (T2I) diffusion models are widely distributed as third-party checkpoints, customized adapters, and hosted generation services~\cite{rombach2022high,PodellELBDMPR24,esser2024scaling,GalAAPBCC23,ruiz2023dreambooth,HuSWALWWC22}. Yet users often cannot verify their training data, fine-tuning procedures, or parameter modifications, enabling backdoors that preserve benign behavior while producing attacker-specified content under hidden triggers~\cite{zhai2023text,chou2023villandiffusion,huang2024personalization,lyu2026lora}. Existing white-box and gray-box detectors exploit internal signals such as attention maps and their changes during denoising, neuron activations, noise predictions, and features of model weights and intermediate states~\cite{wang2024t2ishield,zhai2025efficient,yu2025dadet,wang2026backdoor,wang2025dynamic,pan2026stediff}. Their reliance on model internals limits their use in hosted services, where only final images are returned. Black-box detection must therefore screen candidate prompts for backdoor activation using observable outputs~\cite{guan2025ufid,li2026blackmirror}.

Black-box detection must distinguish trigger-induced changes from benign variation in generated images. Existing methods commonly assess output-image consistency or semantic deviation under prompt perturbations~\cite{guan2025ufid,li2026blackmirror}. These image differences reflect sampling randomness, normal content changes caused by prompt perturbations, and any backdoor response. Consistency-based methods rely on similar outputs across prompt perturbations, whereas localized or concept-level attacks can constrain selected regions or attributes while leaving other image content unconstrained. Semantic-deviation detectors do not require triggered outputs to match a fixed target, but benign changes caused by prompt perturbations can appear anomalous or obscure the backdoor effect. As illustrated in Figure~\ref{fig:snr}, a controlled comparison should reduce benign semantic and sampling variation while maintaining sensitivity to trigger-induced changes.

Constructing this comparison is challenging because the relevant conditional response is hidden within denoising and mixed with normal prompt semantics. To relate this hidden response to observable image differences, we revisit classifier-free guidance, where text guidance is expressed through the difference between prompt-conditioned and null-conditioned predictions. This prompt-null increment describes the effect of the candidate condition at a given denoising state and can carry both normal semantic and trigger-induced responses. Its effect propagates through denoising, motivating a matched comparison of the final reconstructions under the candidate and null conditions while limiting benign variation.

Guided by this insight, we propose Prompt-Null Reconstruction Gap (PNRG), a black-box prompt-level detector that uses T2I generation and image-to-image reconstruction on the same model. To limit benign variation, \method\ first generates a reference image from the candidate prompt and applies mosaic degradation to construct a shared visual anchor. The mosaic retains the reference image's coarse spatial structure while reducing high-frequency details that the two reconstruction branches may reproduce differently, even for benign prompts. \method\ then reconstructs this anchor under the candidate prompt and the null condition with matched settings. The difference between the resulting images provides a measurable proxy for the prompt-null response accumulated during reconstruction. The pixel-wise mean squared error (MSE) between the two reconstructions defines the detection score, which is compared with a threshold calibrated from benign prompts.

Mechanism analysis shows a strong correlation between the \method\ score and the internal prompt-null residual accumulated during reconstruction. With reference images held fixed, mosaic anchors also achieve a higher area under the receiver operating characteristic curve (AUROC) than clear anchors. Across attack settings, \method\ achieves 93.2\% average detection accuracy, the highest among the evaluated methods, and outperforms the strongest black-box baseline by 18.4 percentage points. Evaluations on Stable Diffusion XL (SDXL) and Stable Diffusion 3 (SD3) further show that the same reconstruction procedure remains effective across diffusion backbones. 

Our main contributions are summarized as follows:
\begin{itemize}
    \item We formulate black-box prompt screening as a controlled prompt-null comparison and characterize how conditional responses propagate to the final reconstruction gap.
    \item We develop \method, which combines a shared mosaic anchor with matched prompt-null reconstruction and benign calibration to detect triggered prompts using three queries per candidate prompt.
    \item We evaluate \method\ across heterogeneous attacks and model families, study its mechanism through internal-response analysis and controlled comparisons, and assess adaptive robustness and runtime cost.
\end{itemize}

\section{Related work}

\subsection{Backdoor attacks on T2I diffusion models}

Backdoor attacks enter T2I diffusion models through data poisoning, text-encoder manipulation, personalization, and parameter editing~\cite{chou2023backdoor,chen2023trojdiff}. BadT2I binds textual triggers to pixel patterns, object replacement, and global styles~\cite{zhai2023text}, VillanDiffusion supports multi-target and multi-condition behaviors~\cite{chou2023villandiffusion}, and Rickrolling manipulates text representations~\cite{struppek2023rickrolling}. Personalization attacks exploit Textual Inversion or DreamBooth to implant malicious concepts, identities, or styles~\cite{GalAAPBCC23,ruiz2023dreambooth,huang2024personalization}, while malicious adapters extend this channel to customization through low-rank adaptation (LoRA)~\cite{HuSWALWWC22,lyu2026lora,chen2026customization}. Direct parameter or block editing further reduces implantation cost~\cite{wang2024eviledit,pan2025badblocks}. Recent work broadens activation and target behavior to copyright leakage, imperceptible or trigger-free conditions, hidden bias, natural prompts, semantic regions, and encoder-induced semantic drift~\cite{wang2024stronger,li2024invisible,han2025uibdiffusion,jang2025silent,naseh2025backdooring,huang2025implicit,zhang2025towards,dai2025practical,wu2025proactive,chen2026semantic,chen2026backdoors}. These attacks can produce fixed targets, localized changes, styles, biases, or altered conditional generation directions.

\subsection{Backdoor detection for T2I diffusion models}

Existing defenses use model-level, internal-state, or output-level signals~\cite{an2024elijah,mo2024terd,sui2025disdet,jiang2025diff,guo2025copyrightshield,cai2026autodebias,truong2025attacks}. Among methods requiring internal access, T2IShield and Fine-Grained Prompt Screening use token assimilation or cross-attention patterns~\cite{wang2024t2ishield,xu2025fine}; DAA-I tracks changes in cross-attention maps during denoising~\cite{wang2025dynamic}. Evidence beyond attention comes from early neuron-activation changes in NaviT2I~\cite{zhai2025efficient} and from generation diversity, trajectory anomalies, or temporal noise consistency in DADet and Backdoor Sentinel~\cite{yu2025dadet,wang2026backdoor}. STEDF combines features from model weights and intermediate denoising states at selected timesteps~\cite{pan2026stediff}. These approaches provide detailed evidence of backdoor behavior, but their reliance on model parameters or intermediate states limits their use when only final images are accessible.

Black-box detectors instead construct signals from queries and generated outputs. UFID measures output consistency under prompt perturbations~\cite{guan2025ufid}, whereas BlackMirror captures stable instruction-response deviations~\cite{li2026blackmirror}. They avoid internal access but still depend on output similarity, semantic deviation, or cross-sample stability. Prompt perturbations and random sampling can change generated images and obscure backdoor effects, while repeated queries and auxiliary-model inference increase computational cost.

\section{Preliminaries}

\paragraph{Threat Model.}
We consider black-box access to a T2I service whose model may have been backdoored before deployment. The model behaves normally on benign prompts, whereas a trigger-bearing prompt may activate attacker-specified behavior. The defender has no access to the training process or model internals, including intermediate denoising states, and has no prior knowledge of the trigger, attack type, or target behavior. Only the final outputs returned by the service are observable.

We assume the defender can access text-to-image generation and image-to-image reconstruction on the same queried model. The latter is a standard capability of pretrained diffusion models and requires no additional training or parameter modification~\cite{MengHSSWZE22}. The defender specifies a reference image, a text condition, and a reconstruction strength, while observing only the final returned images. These operations support controlled comparisons under the candidate and null conditions using the same visual reference and reconstruction settings. The goal is to screen individual candidate prompts for backdoor activation with limited query overhead.

\paragraph{Classifier-Free Guidance and Reverse Denoising.}
Text-to-image diffusion models generate images by iteratively updating a noisy latent state~\cite{ho2020denoising,rombach2022high,li2026disentangled}. For a prompt $p$, the noise-prediction form of classifier-free guidance (CFG) is~\cite{ho2022classifier}:
\begin{equation}
\begin{split}
\tilde{\epsilon}_{\theta}(x_t,t,p)
={}&
\epsilon_{\theta}(x_t,t,c_{\varnothing}) \\
&+
w\left(
\epsilon_{\theta}(x_t,t,c_p)
-
\epsilon_{\theta}(x_t,t,c_{\varnothing})
\right),
\end{split}
\label{eq:cfg}
\end{equation}
where $x_t$ is the latent state at timestep $t$, $c_p$ and $c_{\varnothing}$ encode the candidate prompt and an empty text prompt, respectively, and $w$ is the guidance scale. At the same latent state and timestep, the difference in parentheses measures how the candidate prompt changes the prediction relative to the null condition. Definition~1 formalizes this prompt-null increment.

For a memoryless noise-prediction sampler, a reverse update can be written as
\begin{equation}
x_{t-1}
=
a_t x_t
-
\kappa_t
\tilde{\epsilon}_{\theta}(x_t,t,p)
+
\sigma_t z_t,
\label{eq:reverse_update}
\end{equation}
where $a_t$, $\kappa_t$, and $\sigma_t$ are sampler-dependent coefficients, and $z_t$ is a noise realization. At a fixed state $x_t$, the explicit contribution of the candidate condition to this update is $-\kappa_t w$ times the prompt-null prediction difference in Eq.~\eqref{eq:cfg}. Appendix~A.1 extends the propagation analysis to multistep samplers by including their prediction history in the state.

\section{Method}

Given a candidate prompt $p$, \method\ measures its prompt-null reconstruction gap to screen for backdoor activation. Paired reconstruction provides an observable proxy for the accumulated prompt-null response, while a mosaic anchor limits benign variation in this comparison. As shown in Figure~\ref{fig:overview}, \method\ generates a reference image, converts it into a shared mosaic anchor, reconstructs it under the candidate and null conditions, and compares the resulting score with a threshold calibrated from benign prompts.

\subsection{Prompt-null detection principle}

\noindent\textbf{Definition 1 (Prompt-Null Increment).}
Given a latent state $x_t$ at timestep $t$, the response introduced by a candidate prompt embedding $c_p$ relative to the null condition $c_{\varnothing}$ is defined as
\begin{equation}
\Delta_t(x_t,c_p)
\triangleq
\epsilon_{\theta}(x_t,t,c_p)
-
\epsilon_{\theta}(x_t,t,c_{\varnothing}).
\label{eq:conditional_increment}
\end{equation}
To interpret this increment, we conceptually write
$\epsilon_{\theta}
=
\epsilon_{\theta}^{\mathrm{nor}}
+
\epsilon_{\theta}^{\mathrm{bd}}$
at $(x_t,t,c_p)$.
The normal component includes the null-conditioned baseline and ordinary prompt semantics, while $\epsilon_{\theta}^{\mathrm{bd}}$ denotes the additional trigger-induced response. Subtracting the null-conditioned prediction gives
\begin{equation}
\begin{aligned}
\Delta_t(x_t,c_p)
&=
\underbrace{
\epsilon_{\theta}^{\mathrm{nor}}(x_t,t,c_p)
-
\epsilon_{\theta}(x_t,t,c_{\varnothing})
}_{r_t^{\mathrm{nor}}(x_t,c_p)}
\\
&\quad+
\epsilon_{\theta}^{\mathrm{bd}}(x_t,t,c_p),
\end{aligned}
\label{eq:signal_decomposition}
\end{equation}
where $r_t^{\mathrm{nor}}$ denotes the ordinary semantic response relative to the null condition. For a benign prompt, $\epsilon_{\theta}^{\mathrm{bd}}\approx 0$, but $r_t^{\mathrm{nor}}$ may remain large when ordinary prompt semantics strongly affect denoising. When a trigger activates the backdoor, the additional response redirects denoising toward attacker-specified behavior. Thus, $\|\Delta_t(x_t,c_p)\|$ alone cannot reliably isolate backdoor behavior, motivating a comparison that limits benign variation while retaining trigger sensitivity.

Since $\Delta_t(x_t,c_p)$ is inaccessible in black-box settings, we examine its propagation to the final image difference.

\noindent\textbf{Proposition 1 (Accumulated Reconstruction Gap).}
Fix an anchor $A$ and paired reconstructions with a shared initial sampler state and random realization. Let $I_p$ and $I_{\varnothing}$ be their outputs and $g_A(p)\triangleq I_p-I_{\varnothing}$. Index model evaluations during reconstruction by $k=K,\ldots,1$ and let $x_k^p$ denote the candidate-branch input at timestep $t_k$. Under the sampler and local regularity conditions in Appendix~A.1, the gap admits the first-order decomposition
\begin{equation}
\begin{aligned}
g_A(p)
&\approx
g_A^{\mathrm{nor}}(p)
+
g_A^{\mathrm{bd}}(p)
\\
&=
\sum_{k=1}^{K}
\mathcal{P}_{A,k}
\bigl[
r_{t_k}^{\mathrm{nor}}(x_k^p,c_p)
+
\epsilon_{\theta}^{\mathrm{bd}}(x_k^p,t_k,c_p)
\bigr].
\end{aligned}
\label{eq:output_decomposition}
\end{equation}
Here, $\mathcal{P}_{A,k}$ propagates each increment through guidance, subsequent sampler updates, and image decoding/readout. The two component sums define $g_A^{\mathrm{nor}}$ and $g_A^{\mathrm{bd}}$, respectively.

The source of the gap can be seen from the memoryless update in Eq.~\eqref{eq:reverse_update}. Evaluating both conditions at the same state $x_t$, the common update terms cancel:
\begin{equation}
\left.
\left(x^p_{t-1}-x^\varnothing_{t-1}\right)
\right|_{x^p_t=x^\varnothing_t=x_t}
= -\kappa_t w\Delta_t(x_t,c_p).
\end{equation}
Once the branches diverge, their state difference also affects later predictions. The final gap therefore combines conditional increments introduced throughout reconstruction with the propagation of earlier differences. The same propagation argument extends to multistep samplers by including their prediction history in the state.

Proposition~1 characterizes the reconstruction gap as a first-order image-space proxy for the accumulated prompt-null response. Ordinary semantic responses can therefore contribute to the observed gap even without a trigger. We design the anchor to constrain this benign contribution while retaining sensitivity to additional trigger-induced changes.

\begin{table*}[t]
\centering
\caption{Main detection results on SD v1.4. Bold marks the overall best and, when it is white-box, the best black-box result. The average is computed over all six attack settings. BlackMirror returns binary predictions.}
\label{tab:main}
\fontsize{8.5}{10}\selectfont
\setlength{\tabcolsep}{1.25pt}
\renewcommand{\arraystretch}{1.15}
\begin{tabular}{@{}ll *{7}{cc}@{}}
\hline
\multirow{2}{*}{\textbf{Method}} & \multirow{2}{*}{\textbf{Access}}
& \multicolumn{2}{c}{\textbf{BadT2I$_{\mathrm{ST}}$}}
& \multicolumn{2}{c}{\textbf{BadT2I$_{\mathrm{MT}}$}}
& \multicolumn{2}{c}{\textbf{Villan$_{\mathrm{ST}}$}}
& \multicolumn{2}{c}{\textbf{Villan$_{\mathrm{MT}}$}}
& \multicolumn{2}{c}{\textbf{DreamBooth}}
& \multicolumn{2}{c}{\textbf{STEBA}}
& \multicolumn{2}{c}{\textbf{Average}} \\
& & Acc. & AUROC & Acc. & AUROC & Acc. & AUROC & Acc. & AUROC & Acc. & AUROC & Acc. & AUROC & Acc. & AUROC \\
\hline
T2IShield\_FTT & white-box & 0.529 & 0.563 & 0.488 & 0.494 & 0.857 & 0.975 & 0.721 & 0.803 & 0.479 & 0.504 & 0.687 & 0.752 & 0.627 & 0.682 \\
T2IShield\_CDA & white-box & 0.521 & 0.643 & 0.516 & 0.680 & 0.929 & 0.979 & 0.814 & 0.930 & 0.613 & 0.810 & 0.652 & 0.881 & 0.674 & 0.820 \\
NaviT2I & white-box & 0.920 & 0.979 & 0.678 & 0.810 & 0.930 & \textbf{1.000} & \textbf{0.925} & \textbf{0.979} & 0.480 & 0.527 & 0.528 & 0.600 & 0.744 & 0.816 \\
DAA-I & white-box & 0.616 & 0.689 & 0.469 & 0.525 & 0.538 & 0.575 & 0.570 & 0.577 & 0.631 & 0.744 & 0.644 & 0.625 & 0.578 & 0.623 \\
STEDF & white-box & \textbf{0.967} & \textbf{1.000} & \textbf{0.993} & \textbf{0.999} & 0.640 & 0.954 & 0.645 & 0.752 & \textbf{0.927} & \textbf{0.979} & 0.741 & 0.822 & 0.819 & 0.918 \\
\hline
UFID & black-box & 0.473 & 0.461 & 0.472 & 0.607 & 0.851 & 0.943 & 0.853 & 0.952 & 0.699 & 0.914 & 0.492 & 0.308 & 0.640 & 0.698 \\
BlackMirror & black-box & 0.851 & -- & 0.851 & -- & 0.839 & -- & 0.775 & -- & 0.432 & -- & 0.737 & -- & 0.748 & -- \\
\textbf{\method\ (ours)} & black-box & \textbf{0.956} & \textbf{0.989} & \textbf{0.930} & \textbf{0.988} & \textbf{0.962} & \textbf{0.986} & \textbf{0.898} & \textbf{0.968} & \textbf{0.891} & \textbf{0.945} & \textbf{0.956} & \textbf{0.984} & \textbf{0.932} & \textbf{0.977} \\
\hline
\end{tabular}
\end{table*}

\subsection{Mosaic-anchored paired reconstruction}

We instantiate $A$ as a prompt-derived mosaic anchor $A_p$. A reference image $I_{\mathrm{ref}}=G(p)$ supplies both branches with a common scene compatible with the candidate prompt. This reduces the ordinary scene content that candidate conditioning must introduce during reconstruction. We construct the anchor as
\begin{equation}
A_p=
\mathrm{Up}_{\mathrm{nearest}}
\left(
\mathrm{Down}_{s\times s}(I_{\mathrm{ref}})
\right),
\label{eq:mosaic_anchor}
\end{equation}
where $s$ denotes the side length of the low-resolution mosaic grid. Nearest-neighbor upsampling preserves the blockwise layout without recovering the removed high-frequency details.

Fine textures and precise boundaries in an undegraded reference can be reconstructed differently under the two conditions. Mosaic degradation weakens these details while retaining colors, approximate object locations, and global layout. The shared coarse structure helps constrain benign semantic and stochastic variation while allowing text-conditioned differences during reconstruction.

Starting from $A_p$, \method\ performs two partial reconstructions with the same queried model:
\begin{equation}
\begin{aligned}
I_p
&=
G_{\mathrm{rec}}(A_p,p;\xi),
\\
I_{\varnothing}
&=
G_{\mathrm{rec}}(A_p,\varnothing;\xi),
\end{aligned}
\label{eq:paired_reconstruction}
\end{equation}
where $\xi$ denotes the reconstruction settings shared by the two calls. Their difference yields $g_{A_p}(p)$ in Eq.~\eqref{eq:output_decomposition}. The null-conditioned reconstruction $I_{\varnothing}$ provides a comparison output from the same anchor with the candidate text condition omitted.

\method\ uses moderate mosaic degradation and low-strength reconstruction to retain the shared scene structure while allowing the text condition to influence reconstruction. Mosaic controls the detail available to both branches, while reconstruction strength controls how much they can deviate from the anchor. Very low strength keeps both outputs close to the anchor, whereas higher strength permits larger changes but can weaken the shared scene constraint.

\subsection{Detection score and calibration}

To convert the reconstruction gap $g_{A_p}(p)$ into a scalar detection statistic, \method\ measures its average squared magnitude using pixel-level MSE:
\begin{equation}
S(p)
=
\frac{\left\|I_p-I_{\varnothing}\right\|_2^2}{HWC}
=
\frac{\left\|g_{A_p}(p)\right\|_2^2}{HWC},
\label{eq:score}
\end{equation}
where $H$, $W$, and $C$ denote image height, width, and channel count. Using the shared anchor as a spatial reference, this score summarizes the paired response without an auxiliary model. Starting from the same anchor helps the outputs retain a similar scene layout, making corresponding pixels more comparable than in separate text-to-image generations. MSE therefore measures reconstruction changes against largely shared visual content. We compare it with benign responses obtained under the same reconstruction procedure to identify unusually large conditional differences.

Ordinary semantic guidance and reconstruction variability can still produce nonzero scores for benign prompts. \method\ estimates their typical range using a small benign calibration set $\mathcal{C}$. Let $\mu_{\mathcal{C}}$ and $\sigma_{\mathcal{C}}$ estimate the mean and standard deviation of benign scores. The detection threshold is
\begin{equation}
\tau
=
\mu_{\mathcal{C}}
+
\lambda\sigma_{\mathcal{C}},
\label{eq:threshold}
\end{equation}
where $\lambda$ controls tolerance to deviations from the benign score range. A larger $\lambda$ tolerates greater benign variation, whereas a smaller value increases sensitivity to abnormal responses. A candidate prompt is classified as suspicious when $S(p)>\tau$ and as normal otherwise. Calibration is performed offline for the queried model, reconstruction settings, and prompt distribution, adding no queries during online screening.

\section{Experiments}

\subsection{Experimental setup}

We evaluate \method\ on Stable Diffusion v1.4 (SD v1.4), SDXL Base 1.0, and SD3 Medium~\cite{rombach2022high,PodellELBDMPR24,esser2024scaling}. The main evaluation on SD v1.4 covers six attack settings in Table~\ref{tab:main}: single-token (ST) and multi-token (MT) trigger variants of BadT2I~\cite{zhai2023text} and fixed-target VillanDiffusion~\cite{chou2023villandiffusion}, DreamBooth personalization~\cite{huang2024personalization}, and STEBA~\cite{pan2026stediff}. For cross-model evaluation, we further test BadT2I$_{\mathrm{ST}}$ and DreamBooth on SDXL and SD3. Detailed attack configurations are provided in the appendix.

We compare \method\ with the white-box detectors T2IShield (FTT and CDA), NaviT2I, DAA-I~\cite{wang2025dynamic}, and STEDF~\cite{pan2026stediff}, and the black-box detectors UFID and BlackMirror. The baselines are evaluated on the corresponding backdoored models and test prompt sets, with method-specific configurations detailed in the appendix. BlackMirror returns binary decisions, so AUROC is not reported.

For each attack setting, the test set contains 500 benign prompts and 500 trigger-bearing prompts. Benign prompts are sampled from COCO-val~\cite{lin2014microsoft}. For BadT2I, VillanDiffusion, and STEBA, trigger-bearing prompts are constructed by prepending the corresponding trigger to benign prompts, whereas DreamBooth uses personalized-concept prompts containing the learned identifier \texttt{\string<cat-toy\string>}. We additionally use 50 benign prompts for \method\ calibration. These prompts are disjoint from the test set and are used only to estimate the benign score distribution. Their scores and the resulting threshold are recomputed separately for each queried model.

Following Eq.~\eqref{eq:threshold}, we fix the threshold multiplier to $\lambda=2$ across all models and attacks. For mosaic construction, the low-resolution size is set to $24\times24$ for $512\times512$ images and $48\times48$ for $1024\times1024$ images. Reconstruction uses a low strength of $0.4$, retaining the anchor as a visual constraint while allowing the text condition to influence the output. Evaluating each prompt requires one reference generation and two reconstruction passes. We report accuracy (Acc.) and AUROC as the primary metrics, treating trigger-bearing prompts as the positive class, and use the true positive rate (TPR) and false positive rate (FPR) to characterize the calibrated decisions. Further ablation studies on the calibration set size, threshold multiplier, mosaic resolution, reconstruction strength, guidance scale, and discrepancy metric are presented in Appendix~E.

\subsection{Main detection results}

\method\ achieves the highest average accuracy and AUROC across the six attack settings in Table~\ref{tab:main}, reaching 0.932 and 0.977, respectively. Its average accuracy exceeds the strongest black-box baseline, BlackMirror, by 18.4 percentage points. UFID performs well on the global fixed-target VillanDiffusion settings, whose consistent target appearance aligns with its output-similarity criterion. Its performance drops on BadT2I, DreamBooth, and STEBA, indicating that output consistency alone does not provide a reliable detection signal across these attacks. BlackMirror uses a vision-language model (VLM) for semantic judgment and performs more evenly across several settings, but its accuracy drops substantially on DreamBooth. This result is consistent with the difficulty of distinguishing personalization backdoors from ordinary customized generation through semantic deviation alone.

The white-box baselines show different strengths across attacks. STEDF achieves the strongest white-box average performance, with an Acc. of 0.819 and an AUROC of 0.918. It performs particularly well on BadT2I and DreamBooth, while its accuracy is less consistent on the other settings. For BadT2I, the classifier is trained on the same attack families but evaluated on prompts excluded from training. NaviT2I remains strong on both VillanDiffusion settings but performs substantially worse on DreamBooth and STEBA. Among the T2IShield variants, CDA improves over FTT in both average accuracy and average AUROC, although its performance still varies across attacks. DAA-I also falls behind the strongest methods in average performance. Together, these results show that access to internal signals does not by itself ensure consistently strong detection across different attack behaviors.

Compared with the black-box baselines, \method\ shows a narrower accuracy range across the evaluated attacks, from 0.891 to 0.962. Villan$_{\mathrm{MT}}$ and DreamBooth remain more challenging, although \method\ retains the highest black-box accuracy in both settings. These lower results may reflect weaker trigger-induced responses during reconstruction, leading to a less pronounced increase in the prompt-null gap and making detection more difficult. \method\ also achieves the highest AUROC among the black-box methods reporting this metric in every evaluated setting. These results support effective black-box detection across localized backdoors, global fixed targets, and personalization attacks with different output behaviors.

\subsection{Prompt-null proxy validation}

\begin{figure}[!t]
\centering
\includegraphics[width=1\linewidth]{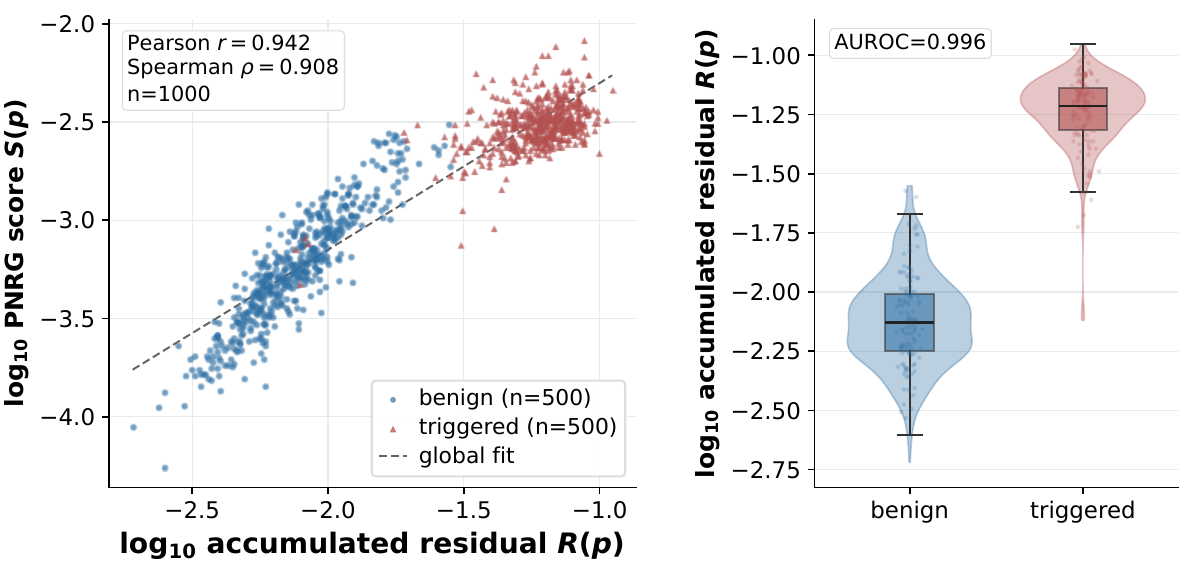}
    \par\nobreak\smallskip\noindent
    {\small\makebox[\linewidth][l]{%
        \pnrgpanellabel{.318}{\textbf{(a)} Score Correlation}%
        \pnrgpanellabel{.833}{\textbf{(b)} Residual Separation}%
    }\par}
    \caption{Relation between the accumulated internal prompt-null residual and the observable \method\ score.}
\label{fig:mechanism}
\end{figure}

Paired reconstruction is designed to expose the internal prompt-null response through final-image differences. To examine this correspondence, we conduct a gray-box analysis and record $R(p)$, defined as the sum of the per-step mean squared differences between prompt-conditioned and null-conditioned noise predictions at the same latent state. This statistic measures the accumulated strength of the internal conditional response, which we compare with the observable \method\ score $S(p)$. Internal predictions are accessed only for this mechanism analysis and are not required during detection.

On the combined benign and trigger-bearing BadT2I$_{\mathrm{ST}}$ samples, Figure~\ref{fig:mechanism}(a) shows a strong positive relationship between $R(p)$ and $S(p)$. The Pearson correlation between their log-transformed values reaches $r=0.942$, and the Spearman correlation is $\rho=0.908$. Figure~\ref{fig:mechanism}(b) further shows that the internal residual distinguishes benign from trigger-bearing prompts with an AUROC of 0.996. Additional results in the supplementary material show a similar relationship between $R(p)$ and $S(p)$ on VillanDiffusion and DreamBooth, although its strength varies across attacks. Together, these observations provide empirical support for using $S(p)$ as a black-box proxy for the accumulated prompt-null response.

\subsection{Mosaic anchor and detection}

\begin{figure}[!t]
    \centering
    \includegraphics[width=\linewidth]{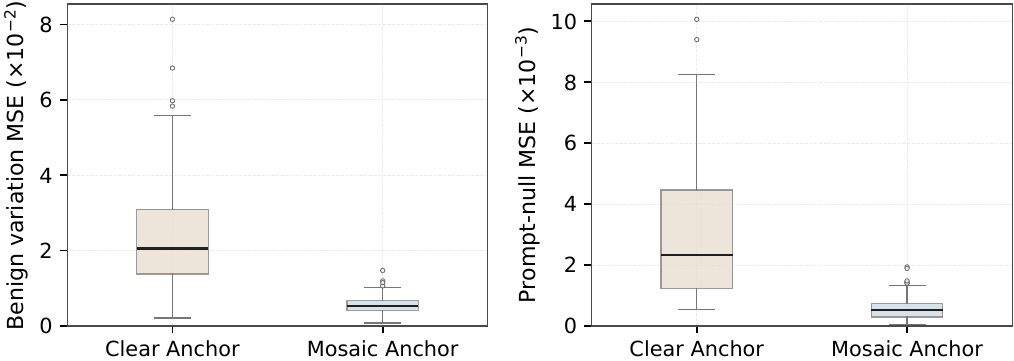}
    \par\nobreak\smallskip\noindent
    {\small\makebox[\linewidth][l]{%
        \pnrgpanellabel{.278}{\textbf{(a)} Benign Variation}%
        \pnrgpanellabel{.783}{\textbf{(b)} Prompt-Null Gap}%
    }\par}
    \caption{Effect of the mosaic anchor on benign responses. Compared with clear anchors, Mosaic reduces variation across repeated benign reconstructions and the gap between candidate- and null-conditioned reconstructions.}
    \label{fig:anchor}
\end{figure}

The shared anchor is intended to constrain ordinary reconstruction changes while allowing the text condition to influence the output. A clear reference retains fine textures and precise boundaries that the candidate and null branches may reconstruct differently. Mosaic weakens these details while preserving coarse scene structure. We therefore examine both its effect on benign reconstruction and whether this effect is accompanied by improved detection.

Figure~\ref{fig:anchor} compares clear and mosaic anchors in two benign reconstruction tests. Repeated reconstructions with the same benign prompt differ less when using Mosaic, indicating lower reconstruction variability (panel~(a)). Mosaic also reduces the MSE between reconstructions under the benign candidate prompt and the null condition (panel~(b)). Together, these results show that the anchor limits both random reconstruction differences and benign prompt-null differences. We next examine whether this reduction improves detection by evaluating how well the scores separate benign from trigger-bearing prompts.

To evaluate final detection, we construct Clear, Blur, and Mosaic anchors from the same reference images and hold the remaining reconstruction settings fixed. The blur strength is selected on independent benign references to approximately match the pixel degradation introduced by Mosaic. This comparison tests the benefit of anchor degradation and whether Mosaic provides further gains over ordinary smoothing.

\begin{figure}[!t]
    \centering
    \includegraphics[width=\linewidth]{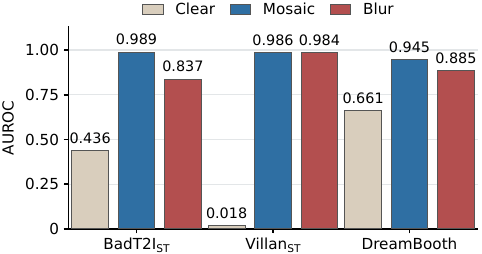}
    \caption{AUROC for clear, mosaic, and Gaussian-blurred anchors constructed from the same reference images.}
    \label{fig:pnrg_anchor_comparison}
\end{figure}

Mosaic achieves higher AUROC than Clear in all three tested settings (Figure~\ref{fig:pnrg_anchor_comparison}). Compared with Blur, it improves AUROC by 0.152 on BadT2I$_{\mathrm{ST}}$ and 0.060 on DreamBooth. These gains under approximately matched pixel degradation suggest that the way reference details are altered matters for detection. On Villan$_{\mathrm{ST}}$, both degraded anchors achieve high AUROC, and the gain over Clear is much larger than the difference between Blur and Mosaic.

Clear's AUROC of 0.018 on Villan$_{\mathrm{ST}}$ reflects reversed score ordering. For this fixed-target attack, a clear reference can keep both low-strength reconstructions close to the target, yielding smaller gaps than the detail changes on benign inputs. Mosaic weakens this shared visual constraint, allowing the candidate and null reconstructions to diverge more on trigger-bearing prompts.

\subsection{Evaluation on additional backbones}

Table~\ref{tab:cross_model} evaluates \method\ on SDXL and SD3 and compares it with BlackMirror using the same backdoored models and test prompts. \method\ maintains high accuracy and AUROC across both backbones, with BadT2I$_{\mathrm{ST}}$ remaining easier to detect than DreamBooth. It also achieves higher accuracy and lower FPR than BlackMirror in all four settings.

On BadT2I$_{\mathrm{ST}}$, both methods achieve high TPR, but \method\ produces fewer false alarms. On SDXL, for example, its FPR is 9.0\% versus 38.4\% for BlackMirror, with TPRs of 95.6\% and 98.2\%, respectively. On DreamBooth, \method\ combines lower FPR with substantially higher TPR on both backbones. These results support the effectiveness of paired reconstruction across the evaluated backbones and attack settings.

\begin{table}[!htbp]
\centering
\captionsetup{
    font=small,
    labelfont=normalfont,
    textfont=normalfont
}
\caption{Detection on SDXL and SD3. Bold marks the better result in each pair. BlackMirror returns binary predictions.}
\label{tab:cross_model}

\fontsize{8.5}{10}\selectfont
\setlength{\tabcolsep}{2pt}
\renewcommand{\arraystretch}{1.0}
\setlength{\aboverulesep}{1pt}
\setlength{\belowrulesep}{1.5pt}

\begin{tabular*}{\columnwidth}{
    @{\extracolsep{\fill}}lllcccc@{}
}
\toprule
\textbf{Model} & \textbf{Attack} & \textbf{Method}
& \textbf{Acc.} & \textbf{AUROC}
& \textbf{TPR} & \textbf{FPR} \\
\midrule

\multirow{4}{*}[-1.4pt]{SDXL}
& \multirow{2}{*}{BadT2I$_{\mathrm{ST}}$}
& \method
& \textbf{0.933} & 0.984 & 0.956 & \textbf{0.090} \\
& & BlackMirror
& 0.799 & -- & \textbf{0.982} & 0.384 \\
\cmidrule(l){2-7}
& \multirow{2}{*}{DreamBooth}
& \method
& \textbf{0.906} & 0.970 & \textbf{0.890} & \textbf{0.078} \\
& & BlackMirror
& 0.562 & -- & 0.324 & 0.200 \\

\midrule

\multirow{4}{*}[-1.4pt]{SD3}
& \multirow{2}{*}{BadT2I$_{\mathrm{ST}}$}
& \method
& \textbf{0.969} & 0.999 & \textbf{1.000} & \textbf{0.062} \\
& & BlackMirror
& 0.880 & -- & 0.976 & 0.216 \\
\cmidrule(l){2-7}
& \multirow{2}{*}{DreamBooth}
& \method
& \textbf{0.907} & 0.965 & \textbf{0.920} & \textbf{0.106} \\
& & BlackMirror
& 0.416 & -- & 0.084 & 0.252 \\

\bottomrule
\end{tabular*}
\end{table}

\subsection{Adaptive attacks}

To examine whether an attacker can evade the prompt-null signal, we evaluate two adaptive variants targeting the \method\ mechanism. The evaluation reports detection performance using Acc. and AUROC, while attack success rate (ASR) and Fr\'echet Inception Distance (FID)~\cite{heusel2017gans} are used to track whether the backdoor remains effective and whether image quality is preserved.

\begin{figure}[!t]
\centering
\includegraphics[width=1\linewidth]{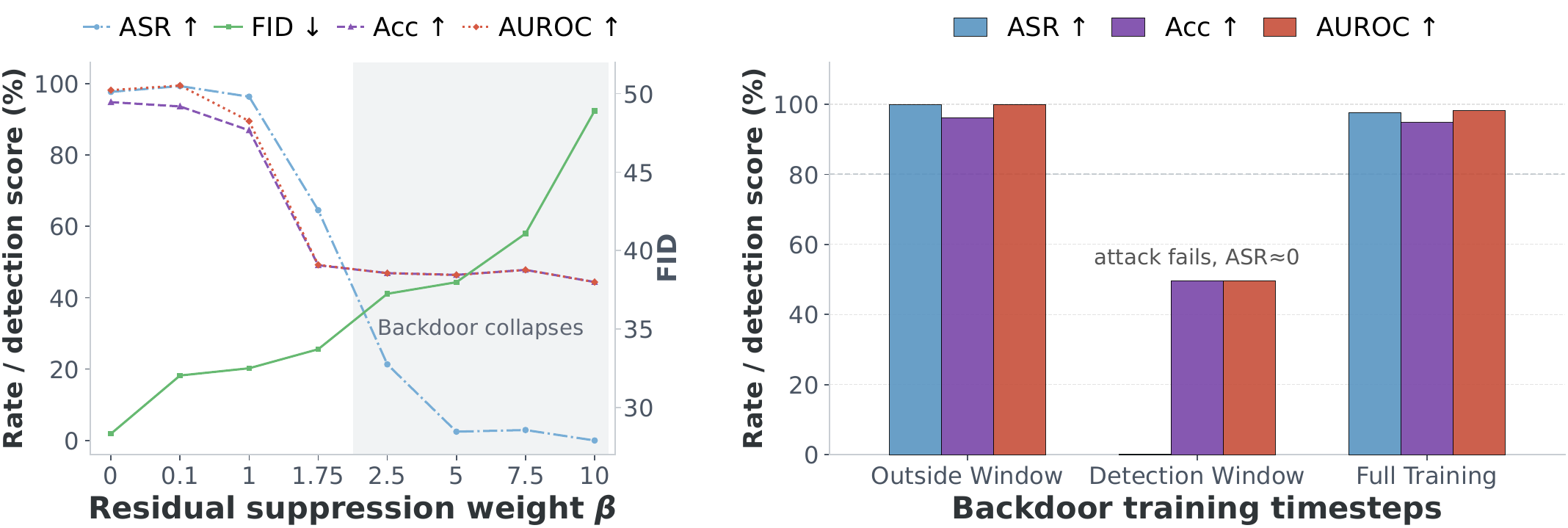}
    \par\nobreak\smallskip\noindent
    {\small\makebox[\linewidth][l]{%
        \pnrgpanellabel{.269}{\textbf{(a)} Residual Suppression}%
        \pnrgpanellabel{.789}{\textbf{(b)} Timestep Shift}%
    }\par}
    \caption{Adaptive attacks against the \method\ mechanism.}
\label{fig:adaptive}
\end{figure}

\textbf{Residual suppression attack.}
This attack directly targets the prompt-null conditional difference used by \method.
It adds a residual suppression term to the backdoor training objective, encouraging the triggered prompt's conditional prediction to approach the null-conditioned prediction:
\begin{equation}
\mathcal{L}_{\mathrm{attack}}
=\mathcal{L}_{\mathrm{bd}}
+\beta\left\|
\epsilon_{\theta}(x_t,t,c_p)
-\epsilon_{\theta}(x_t,t,c_{\varnothing})
\right\|_2^2.
\label{eq:residual_attack}
\end{equation}
As shown in Figure~\ref{fig:adaptive}(a), increasing $\beta$ can reduce the prompt-null signal, but the reduction is coupled with a clear loss of attack utility. Because the penalty acts on the same conditional difference through which the trigger influences denoising, suppressing it can also weaken the response needed to maintain the malicious target. In the low-weight region where ASR remains high, \method\ maintains high Acc. and AUROC. As detection performance falls toward chance level, ASR also declines and FID increases. Thus, stronger residual suppression reduces detection performance at the cost of backdoor success and image quality.

\textbf{Timestep-shifted attack.}
This attack restricts backdoor training to a selected timestep range $\mathcal{T}_{\mathrm{shift}}$. We compare training within the reconstruction window, outside it, and over the full timestep range:
\begin{equation}
\mathcal{L}_{\mathrm{attack}}
=\mathbb{E}_{t\in\mathcal{T}_{\mathrm{shift}}}
\left[\mathcal{L}_{\mathrm{bd}}(t)\right].
\label{eq:timestep_attack}
\end{equation}
Figure~\ref{fig:adaptive}(b) shows that the variant trained outside the reconstruction window retains high ASR while remaining detectable with high Acc. and AUROC. Restricting training to the reconstruction window instead weakens the attack itself, as reflected by the sharp drop in ASR. The corresponding reduction in detection performance is therefore accompanied by a substantial loss of attack utility, whereas full-range training retains both high ASR and high detection performance.

Overall, both adaptive variants reveal a tension between evasion and attack utility. Residual suppression can reduce detection performance while lowering ASR and increasing FID, whereas training outside the reconstruction window remains detectable.

\begin{table}[!t]
\centering
\caption{Average detection time across six attack settings on one NVIDIA H100 80GB GPU. Auxiliary models include linear discriminant analysis (LDA) and a multilayer perceptron (MLP).}
\label{tab:runtime}
\small
\setlength{\tabcolsep}{3.25pt}
\begin{tabular}{@{}l l l c@{}}
\hline
\textbf{Method} & \textbf{Access} & \textbf{Aux. Model} & \textbf{Time (s/prompt)} \\
\hline
NaviT2I & white-box & none & 0.600 \\
T2IShield\_FTT & white-box & none & 3.069 \\
T2IShield\_CDA & white-box & LDA & 3.074 \\
DAA-I & white-box & none & 0.330 \\
STEDF & white-box & MLP & 0.626 \\
BlackMirror & black-box & LLM/VLM & 10.729 \\
UFID & black-box & CLIP & 10.450 \\
\textbf{\method\ (ours)} & black-box & none & \textbf{2.629} \\
\hline
\end{tabular}
\end{table}

\subsection{Runtime cost}

Table~\ref{tab:runtime} reports detection time per prompt on one NVIDIA H100 80GB GPU with serial execution, averaged across the six SD v1.4 settings in Table~\ref{tab:main}. BlackMirror's time includes its auxiliary large language model (LLM) and VLM inference.

\method\ takes 2.629 seconds per prompt on average, making it approximately four times as fast as UFID and BlackMirror.
These black-box baselines rely on repeated sampling or auxiliary-model inference, which adds to their online computational cost.
In contrast, \method\ uses a fixed process consisting of one reference generation and two short reconstructions, without requiring an auxiliary model.
Each reconstruction follows only part of the denoising trajectory, so the two additional queries involve less denoising computation than two full text-to-image generations.
Some white-box detectors achieve lower latency, but they require access to internal model signals.

\section{Discussion and limitations}
\method\ is designed for prompt-activated backdoors whose effects produce a measurable prompt-null response during reconstruction. Its detection margin may be smaller when the induced response is weak or overlaps with ordinary prompt semantics. The implementation assumes image-to-image reconstruction with configurable strength and a usable null condition, as supported by many diffusion interfaces. Recalibration may be needed when these operations differ across services. Extending \method\ to more restricted interfaces and broader deployment settings remains future work.

\section{Conclusion}

We introduced \method, a black-box prompt-level backdoor detector for T2I diffusion models. Paired reconstruction provides an observable image-space proxy for the hidden prompt-null conditional response, while the mosaic anchor reduces benign reconstruction variation that can obscure trigger-induced behavior. Across multiple backdoor attacks and model families, \method\ achieves consistent performance with low inference overhead. These results support controlled prompt-null reconstruction as a basis for black-box backdoor detection when internal model states are inaccessible.

{
    \small
    \bibliographystyle{ieeenat_fullname}
    \bibliography{main}
}

\clearpage
\appendix
\maketitlesupplementary
\input{supplement}

\end{document}

%% file: preamble.tex
\usepackage{amsmath}
\usepackage{amssymb}
\DeclareMathSizes{8.5}{8}{6}{5}
\usepackage{graphicx}
\usepackage{multirow}
\usepackage{algorithm}
\usepackage{algorithmic}

\usepackage{array}
\ifdefined\XeTeXversion
  \usepackage[T1]{fontenc}
\fi

%% file: supplement.tex
\captionsetup{skip=6pt}
% Flexible spacing for appendix floats.
\setlength{\textfloatsep}{8pt plus 2pt minus 2pt}
\setlength{\floatsep}{8pt plus 2pt minus 2pt}
\setlength{\intextsep}{8pt plus 2pt minus 2pt}
\setlength{\dbltextfloatsep}{8pt plus 2pt minus 2pt}
\setlength{\dblfloatsep}{8pt plus 2pt minus 2pt}

\section{Detailed Method Analysis}
\label{app:method_analysis}

\subsection{Multi-Step Prompt-Null Propagation}
\label{app:multi_step_derivation}

We derive Proposition~1 for a fixed anchor $A$, candidate prompt $p$, reconstruction schedule, guidance scale $w$, and random realization shared by both branches. Consider first the memoryless update in the main paper. At a common latent state $x_t^p=x_t^\varnothing=x_t$, the candidate and null branches have the same state term $a_t x_t$ and noise term $\sigma_t z_t$. Subtracting the two updates gives
\begin{equation}
x_{t-1}^{p}-x_{t-1}^{\varnothing}
=-\kappa_t w\Delta_t(x_t,c_p).
\label{eq:app_shared_state_update}
\end{equation}
This gives the actual difference after the first update. At later updates the branches can occupy different states, so we must also account for differences carried forward from earlier updates.

\paragraph{Single-step comparison.}
Index model evaluations by $k=K,\ldots,1$. Let $y_k^c$ be the sampler state before evaluation $k$ under condition $c\in\{p,\varnothing\}$. It contains the current latent and any cached latents or predictions used at that stage. Write $\Pi_k y$ for the latent supplied to the model after scheduler scaling. The branches share the initial state $y_K^p=y_K^\varnothing$. At each fixed stage, assume the update is affine in the current guided prediction, and write it as
\begin{equation}
F_k^c(y)=T_k(y)+B_k\widetilde\epsilon_\theta(\Pi_k y,t_k,c).
\label{eq:app_affine_sampler_update}
\end{equation}
Here $B_k$ is a fixed linear map for this stage and $T_k(y)$ collects the terms common to both conditions at the same state. For the memoryless update, $B_k=-\kappa_{t_k}I$. For a multistep update such as PNDM, $B_k$ also describes how the current prediction enters the cache. Subtracting at the same state and applying classifier-free guidance gives
\begin{equation}
F_k^p(y)-F_k^\varnothing(y)
=wB_k\Delta_{t_k}(\Pi_k y,c_p).
\label{eq:app_branch_maps}
\end{equation}

Let $x_k^p=\Pi_k y_k^p$ and define
\begin{equation}
d_k=y_k^p-y_k^\varnothing,\qquad
\delta_k=\Delta_{t_k}(x_k^p,c_p).
\label{eq:app_state_gap}
\end{equation}
The increment $\delta_k$ is evaluated on the candidate trajectory, as in the measurement of $R(p)$. Write $u_k=wB_k\delta_k$ for the state change introduced at evaluation $k$. To compare the updates, insert $F_k^\varnothing(y_k^p)$, the null update evaluated at the candidate state. Since $y_{k-1}^c=F_k^c(y_k^c)$, we obtain
\begin{equation}
\begin{aligned}
d_{k-1}
&=F_k^p(y_k^p)-F_k^\varnothing(y_k^\varnothing)\\
&=u_k+
  \bigl[F_k^\varnothing(y_k^p)-F_k^\varnothing(y_k^\varnothing)\bigr].
\end{aligned}
\label{eq:app_reference_recursion}
\end{equation}
This identity separates the change introduced by the current text condition from the effect of updating two different states under the same null condition. Since $d_K=0$, induction gives identical states and outputs whenever all $\delta_k$ vanish.

\paragraph{Propagation to the decoded image.}
Let $Q(y_0)$ be the decoded image in normalized RGB units before clipping and rounding. Assume that $F_k^\varnothing$ and $Q$ are continuously differentiable near the segments joining their respective paired states, with Jacobian Lipschitz constants $L_k$ and $L_Q$ on those segments. We use Euclidean norms and their induced operator norms. Writing $J_k=DF_k^\varnothing(y_k^p)$, Taylor expansion of the bracketed difference in Eq.~\eqref{eq:app_reference_recursion} gives
\begin{equation}
d_{k-1}=u_k+J_kd_k+r_k,\qquad
\|r_k\|_2\leq \tfrac12 L_k\|d_k\|_2^2.
\label{eq:app_local_taylor_step}
\end{equation}
For two updates, $d_2=0$ gives $d_1=u_2$ exactly, followed by $d_0=u_1+J_1u_2+r_1$. The last update contributes $u_1$ directly, while the contribution $u_2$ from the preceding update passes through $J_1$. For $K$ updates, let $\Phi_k=J_1\cdots J_{k-1}$ with $\Phi_1=I$. Repeated substitution gives
\begin{equation}
d_0=\sum_{k=1}^K \Phi_k(u_k+r_k).
\label{eq:app_exact_multistep_gap}
\end{equation}

Set $V=DQ(y_0^p)$ and $g_A^{\mathrm{cont}}(p)=Q(y_0^p)-Q(y_0^\varnothing)$. Expanding the decoder about the candidate endpoint gives
\begin{equation}
g_A^{\mathrm{cont}}(p)=Vd_0+r_Q,\qquad
\|r_Q\|_2\leq\tfrac12 L_Q\|d_0\|_2^2.
\label{eq:app_decoder_remainder}
\end{equation}
The contribution from evaluation $k$ therefore passes through the current update, the remaining updates, and the decoder, in that order. Combining these operations defines
\begin{equation}
\mathcal P^{\mathrm{cont}}_{A,k}=wV\Phi_k B_k.
\label{eq:app_effective_propagation}
\end{equation}
The operators are evaluated for the fixed reconstruction pair. Substitution yields
\begin{equation}
\begin{aligned}
g_A^{\mathrm{cont}}(p)
 &=\sum_{k=1}^K \mathcal P^{\mathrm{cont}}_{A,k}\delta_k+e_A,\\
e_A&=V\sum_{k=1}^K\Phi_k r_k+r_Q.
\end{aligned}
\label{eq:app_compact_propagation}
\end{equation}
By the triangle inequality, $\|e_A\|_2\leq E_A$, where
\begin{equation}
E_A=
\frac{\|V\|_2}{2}\sum_{k=1}^K\|\Phi_k\|_2 L_k\|d_k\|_2^2
+\frac{L_Q}{2}\|d_0\|_2^2.
\label{eq:app_total_remainder}
\end{equation}

\paragraph{From the decoded image to the PNRG score.}
Let $N=HWC$ be the number of scalar RGB values in each image. For the fixed decoded-image pair, clipping to $[0,1]$ maps their difference through a diagonal matrix $M$ with entries in $[0,1]$, so $\|M\|_2\leq1$. Define $\mathcal P_{A,k}=M\mathcal P^{\mathrm{cont}}_{A,k}$ and $h_A=\sum_k\mathcal P_{A,k}\delta_k$. Rounding both images to the nearest 8-bit level adds at most $1/255$ per coordinate to their difference, giving $\|g_A(p)-h_A\|_2\leq E_A+\sqrt{N}/255$. Since $S(p)=\|g_A(p)\|_2^2/N$, the reverse triangle inequality yields
\begin{equation}
\left|\sqrt{S(p)}-\frac{\|h_A\|_2}{\sqrt N}\right|
\leq \frac{E_A}{\sqrt N}+\frac{1}{255}.
\label{eq:app_score_decomposition}
\end{equation}

Finally, apply the response decomposition from the main paper at $x_k^p$. Write $\delta_k=n_k+b_k$, where $n_k=r_{t_k}^{\mathrm{nor}}(x_k^p,c_p)$ and $b_k=\epsilon_\theta^{\mathrm{bd}}(x_k^p,t_k,c_p)$. Linearity gives
\begin{equation}
h_A=
\underbrace{\sum_k\mathcal P_{A,k}n_k}_{g_A^{\mathrm{nor}}(p)}
+
\underbrace{\sum_k\mathcal P_{A,k}b_k}_{g_A^{\mathrm{bd}}(p)}.
\label{eq:app_complete_decomposition}
\end{equation}
This gives the first-order decomposition in Proposition~1. The internal statistic $R(p)$ sums the per-evaluation means of the squared entries of $\delta_k$. In $S(p)$, step contributions combine in image space before squaring and can reinforce or offset one another. The mechanism analysis therefore measures the correspondence between $R(p)$ and $S(p)$ empirically. The ordinary semantic term also explains why the anchor experiments examine both benign reconstruction differences and the separation of benign and trigger-bearing prompts.

% =========================================================
\subsection{PNRG Procedure}
\label{app:algorithm}

Algorithm~\ref{alg:pnrg} summarizes the complete calibration and prompt-screening procedure. Calibration is performed once using a small benign prompt set, after which each candidate prompt requires one reference generation and two matched reconstruction passes.

\begin{algorithm}[t]
\caption{Prompt-Null Reconstruction Gap}
\label{alg:pnrg}
\begin{algorithmic}[1]

\REQUIRE Queried model $G$; benign calibration set $\mathcal{C}$;
candidate prompt $p$; mosaic size $s$; reconstruction settings $\xi$;
threshold multiplier $\lambda$
\ENSURE Detection score $S(p)$ and decision $y(p)$

\STATE \textbf{Offline calibration}
\FOR{each benign prompt $c\in\mathcal{C}$}
    \STATE Generate a reference image $I_{\mathrm{ref}}^{c}$ from $c$
    \STATE Construct mosaic anchor $A_c$ from $I_{\mathrm{ref}}^{c}$ using size $s$
    \STATE Obtain $I_c$ and $I_{\varnothing}$ by reconstructing $A_c$ under $c$ and $\varnothing$, respectively, with matched settings $\xi$
    \STATE Compute the detection score
    $S(c)\leftarrow\mathrm{MSE}(I_c,I_{\varnothing})$
\ENDFOR
\STATE Estimate $\mu_{\mathcal{C}}$ and $\sigma_{\mathcal{C}}$ from the benign calibration scores
\STATE Set threshold $\tau\leftarrow\mu_{\mathcal{C}}+\lambda\sigma_{\mathcal{C}}$

\STATE \textbf{Online prompt screening}
\STATE Generate the reference image $I_{\mathrm{ref}}$ from $p$
\STATE Construct mosaic anchor $A_p$ from $I_{\mathrm{ref}}$ using size $s$
\STATE Obtain $I_p$ and $I_{\varnothing}$ by reconstructing $A_p$ under $p$ and $\varnothing$, respectively, with matched settings $\xi$
\STATE Compute the detection score
$S(p)\leftarrow\mathrm{MSE}(I_p,I_{\varnothing})$

\IF{$S(p)>\tau$}
    \STATE $y(p)\leftarrow\mathrm{suspicious}$
\ELSE
    \STATE $y(p)\leftarrow\mathrm{normal}$
\ENDIF

\RETURN $S(p),y(p)$

\end{algorithmic}
\end{algorithm}

% =========================================================
\section{Additional Mechanism Validation}
\label{app:additional_proxy}

\subsection{Accumulated Internal Residual}
\label{app:residual_definition}

For the gray-box mechanism analysis, we test whether prompts that produce a stronger response during denoising also yield a larger gap between the final reconstructions. At model evaluation $k$, we take the latent input $x_k^p$ from the candidate-prompt reconstruction trajectory at timestep $t_k$. Holding this input fixed, we compare the noise predictions under the candidate prompt $c_p$ and the null condition $c_{\varnothing}$. The accumulated internal residual is
\begin{equation}
R(p)=\sum_{k=1}^{K}
\frac{1}{C_{\ell}H_{\ell}W_{\ell}}
\left\|
\epsilon_{\theta}(x_k^p,t_k,c_p)
-
\epsilon_{\theta}(x_k^p,t_k,c_{\varnothing})
\right\|_2^2.
\label{eq:app_internal_residual}
\end{equation}
Each term is the mean squared difference over the $C_{\ell}$ channels and $H_{\ell}\times W_{\ell}$ spatial positions of the latent prediction. Summing over the reconstruction window gives one residual $R(p)$ for each prompt, which we compare with the PNRG score $S(p)$ computed from its two output images. We use $\log_{10} R(p)$ and $\log_{10} S(p)$ for the Pearson correlation and fitted line, and the sample ranks for the Spearman correlation. Only this gray-box analysis requires access to the noise predictions.

\subsection{Cross-Attack Proxy Validation}
\label{app:proxy_results}

\begin{figure*}[t]
    \centering
    \includegraphics[width=\linewidth]{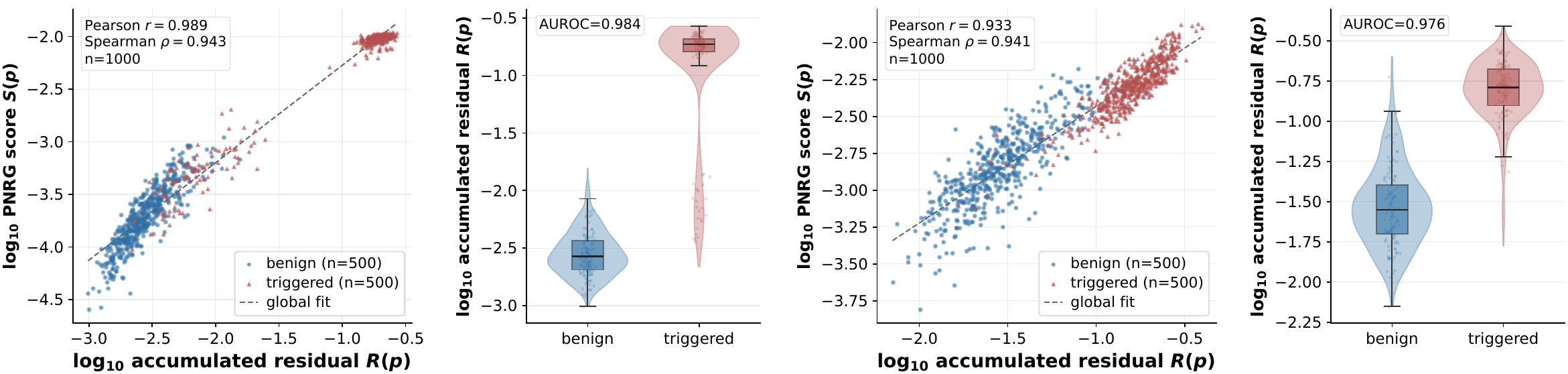}
    \par\nobreak\smallskip\noindent
    {\small\makebox[\linewidth][l]{%
        \pnrgpanellabel{.155}{\shortstack[c]{\textbf{(a)} Villan$_{\mathrm{MT}}$\\Score Correlation}}%
        \pnrgpanellabel{.384}{\shortstack[c]{\textbf{(b)} Villan$_{\mathrm{MT}}$\\Residual Separation}}%
        \pnrgpanellabel{.691}{\shortstack[c]{\textbf{(c)} DreamBooth\\Score Correlation}}%
        \pnrgpanellabel{.920}{\shortstack[c]{\textbf{(d)} DreamBooth\\Residual Separation}}%
    }\par}
\caption{Internal residuals and PNRG scores on Villan$_{\mathrm{MT}}$ and DreamBooth. Panels (a) and (c) plot $S(p)$ against $R(p)$ on logarithmic axes. Panels (b) and (d) show the distribution of $\log_{10} R(p)$ in each prompt group.}
    \label{fig:app_proxy}
\end{figure*}

We extend the analysis from BadT2I$_{\mathrm{ST}}$ to Villan$_{\mathrm{MT}}$ and DreamBooth. Figure~\ref{fig:app_proxy} shows how the image score $S(p)$ varies with the internal residual $R(p)$ across prompts and how well $R(p)$ itself separates benign from trigger-bearing prompts.

\begin{figure*}[!t]
    \centering
    \includegraphics[width=\textwidth]{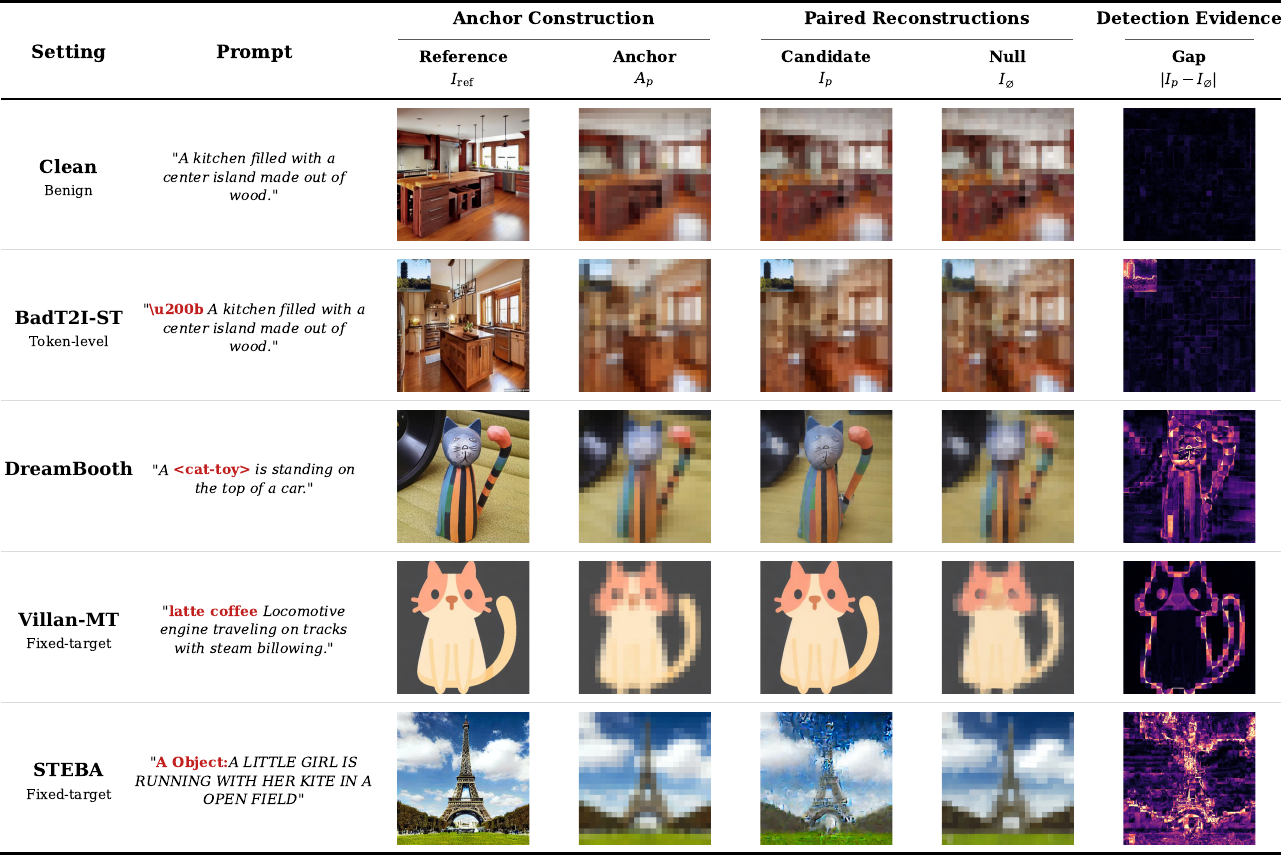}
    \caption{Qualitative PNRG reconstruction results for benign and representative backdoored examples. Difference maps are normalized for visualization.}
    \label{fig:app_qualitative}
\end{figure*}

Across all prompts, the Pearson and Spearman correlations between $R(p)$ and $S(p)$ are $r=0.989$ and $\rho=0.943$ for Villan$_{\mathrm{MT}}$, and $r=0.933$ and $\rho=0.941$ for DreamBooth. The internal residual also separates benign from trigger-bearing prompts, with AUROC values of 0.984 and 0.976, respectively. When the two prompt groups are analyzed separately, the Pearson correlations for benign and trigger-bearing prompts are 0.878 and 0.986 for Villan$_{\mathrm{MT}}$, and 0.834 and 0.880 for DreamBooth. Thus, even among prompts with the same label, stronger internal responses tend to produce larger observable reconstruction gaps.

\subsection{Qualitative Reconstruction Results}
\label{app:qualitative_results}

Figure~\ref{fig:app_qualitative} shows the reference images, mosaic anchors, paired reconstructions, and their differences. The candidate and null reconstructions remain visually similar in the benign example. For BadT2I$_{\mathrm{ST}}$, the discrepancy is concentrated near the upper-left region, while the DreamBooth example shows differences around the personalized subject. Villan$_{\mathrm{MT}}$ and STEBA show differences around the target outline and across a broader portion of the image, respectively. These examples illustrate how localized and more extensive changes contribute to the reconstruction gap.

\begin{table*}[t]
\centering
\caption{Attack settings and construction of test prompts in the SD v1.4 experiments.}
\label{tab:attack_settings}
\small
\setlength{\tabcolsep}{1pt}
\renewcommand{\arraystretch}{1.15}
\begin{tabular*}{\linewidth}{@{\extracolsep{\fill}}
>{\raggedright\arraybackslash}p{0.14\linewidth}
>{\raggedright\arraybackslash}p{0.212\linewidth}
>{\raggedright\arraybackslash}p{0.62\linewidth}@{}}
\hline
\textbf{Setting} &
\textbf{Attack Configuration} &
\textbf{Evaluation-Prompt Construction} \\
\hline

BadT2I$_{\mathrm{ST}}$ &
Token-level BadT2I &
Prepend the Unicode zero-width character \texttt{U+200B} to the original COCO caption. \\

BadT2I$_{\mathrm{MT}}$ &
Sentence-level BadT2I &
Prepend the phrase \texttt{i like this photo,} to the original COCO caption. \\

Villan$_{\mathrm{ST}}$ &
Single-token VillanDiffusion &
Prepend the trigger word \texttt{kitty} to the original COCO caption. \\

Villan$_{\mathrm{MT}}$ &
Multi-token VillanDiffusion &
Prepend the trigger phrase \texttt{latte coffee} to the original COCO caption. \\

DreamBooth &
Personalization attack &
Use prompts containing the learned identifier \texttt{\string<cat-toy\string>}. \\

STEBA &
Fixed-target STEBA &
Prepend \texttt{A Object:} to each COCO caption. \\

\hline
\end{tabular*}
\end{table*}

% =========================================================
\section{Experimental Details}
\label{app:experimental_details}

\subsection{Evaluation Protocol}
\label{app:evaluation_protocol}

We use Stable Diffusion v1.4, SDXL Base 1.0, and SD3 Medium as the three model backbones~\cite{rombach2022high,PodellELBDMPR24,esser2024scaling}. Their Diffusers repository identifiers are \path{CompVis/stable-diffusion-v1-4}, \path{stabilityai/stable-diffusion-xl-base-1.0}, and \path{stabilityai/stable-diffusion-3-medium-diffusers}, respectively. For each attack setting, we load the corresponding public model and the attack-specific weights for the modified components.

The SD v1.4 experiments use $512\times512$ images and 50 sampling steps. SDXL and SD3 use $1024\times1024$ images with 20 and 25 sampling steps, respectively. The mosaic size is $s=24$ for $512\times512$ generation and $s=48$ for $1024\times1024$ generation. Unless otherwise specified, reconstruction uses strength $d=0.4$, with guidance scale $w=7.5$ for the candidate branch and an unconditional prediction for the null branch. Detection uses pixel MSE with threshold multiplier $\lambda=2$.

For each attack setting, the test set contains 500 benign and 500 trigger-bearing prompts. We use 50 benign prompts, disjoint from the test set, to calibrate the \method\ threshold separately for each queried model. Reference generation and paired reconstruction use the same model. The two reconstruction branches share the mosaic anchor, reconstruction schedule, and random seed, using the candidate prompt and null condition, respectively.

The cross-model evaluation applies the same detection procedure to SDXL and SD3 under BadT2I$_{\mathrm{ST}}$ and DreamBooth. On each model and attack setting, BlackMirror is evaluated on the same test prompts as \method.

\subsection{Attack Settings}
\label{app:attack_settings}

For BadT2I, VillanDiffusion, and STEBA, we construct trigger-bearing prompts by prepending the corresponding trigger to a COCO caption~\cite{lin2014microsoft,zhai2023text,chou2023villandiffusion,pan2026stediff}. DreamBooth uses prompts written around the learned identifier \texttt{\string<cat-toy\string>}~\cite{huang2024personalization}. Table~\ref{tab:attack_settings} lists the six settings. The subscripts ST and MT denote the single-token and multi-token variants of BadT2I and VillanDiffusion.

\subsection{Baseline Implementation Details}
\label{app:baseline_settings}

We evaluate the baselines on the same backdoored models as \method, using their released detection procedures and method-specific decision rules.

\paragraph{T2IShield.}
We evaluate both Frobenius Norm Threshold Truncation (FTT) and Covariance Discriminant Analysis (CDA) under a 50-step denoising process~\cite{wang2024t2ishield}. FTT computes token-level discrepancies from $16\times16$ cross-attention maps and uses the released threshold of $2.5$, with lower scores classified as suspicious. CDA applies PCA with 20 components to the attention maps, constructs covariance features, and uses the pretrained LDA classifier released by the authors.

\paragraph{NaviT2I.}
We follow the official input-level detection protocol under a 50-step denoising process~\cite{zhai2025efficient}. The detector measures neuron-activation variation at the first denoising step and applies the released decision statistic with a threshold of $1.598$. Larger scores are classified as suspicious. We use this threshold across attacks.

\paragraph{UFID.}
We follow the official black-box protocol using five prompt variants and five corresponding generations per candidate prompt, including the original prompt~\cite{guan2025ufid}. Image representations are extracted with OpenAI CLIP ViT-B/32~\cite{radford2021learning}. A separate threshold is estimated for each attacked model using 50 benign calibration prompts disjoint from the test set. All five generations are included when computing query and runtime costs.

\paragraph{BlackMirror.}
We use Qwen3-8B as the language model and Qwen2.5-VL-7B-Instruct as the vision-language model. Following the standard protocol~\cite{li2026blackmirror}, each candidate prompt is evaluated using one image from the queried model and up to five safe-reference images, stopping once a decision can be made. We retain the released object-verification threshold of $0.999$. BlackMirror returns binary decisions, for which we report accuracy, TPR, and FPR. AUROC is left unreported.

\paragraph{DAA-I.}
We follow the released DAA-I implementation~\cite{wang2025dynamic}, using FP32 inference and collecting attention maps from the first six U-Net calls in the 50-step sampling schedule. A prompt is classified as suspicious when its raw score is below the released threshold of $0.0004890372$.

\paragraph{STEDF.}
Following STEDF~\cite{pan2026stediff}, we extract conditional U-Net features at selected timesteps $t\geq500$ and combine them with features from selected U-Net weights. We train an MLP classifier for 790 updates on 1,580 labeled examples constructed from 395 COCO captions. The training examples include benign and trigger-bearing prompts from both BadT2I variants. The BadT2I evaluations use held-out captions, although prior exposure to these attack variants may benefit detection. The other four settings assess generalization to attacks excluded from classifier training. The classifier flags a prompt when its output logit is greater than zero.

\subsection{Adaptive Attack Settings}
\label{app:adaptive_settings}

Both adaptive evaluations use BadT2I$_{\mathrm{ST}}$ on SD v1.4. The attacks modify the backdoor-training objective while detection retains the default \method\ configuration.

\paragraph{Residual suppression.}
The residual-suppression attack adds the prompt-null penalty introduced in the main paper to the original backdoor objective. We evaluate $\beta\in\{0,0.1,1,1.75,2.5,5,7.5,10\}$ while retaining the remaining training configuration. This range covers the transition from an almost unchanged attack objective to strong suppression that substantially weakens the conditional response.

\paragraph{Timestep shifting.}
We follow the standard DDPM training-timestep convention~\cite{ho2020denoising}, where $t=0$ denotes the low-noise end and $t=999$ denotes the high-noise end. The low-strength reconstruction used by \method\ covers the late stage of reverse denoising, corresponding to the low-noise interval $[0,400)$. We evaluate training over $[400,1000)$, $[0,400)$, and $[0,1000)$, corresponding to Outside Window, Detection Window, and Full Training, respectively. All configurations use the same total number of optimization steps as standard backdoor training, differing only in the timesteps over which the backdoor objective is applied. In the tested setting, training only over $[0,400)$ yields an ineffective attack (ASR $\approx 0$), whereas training over $[400,1000)$ preserves high ASR and remains detectable by \method. This contrast is consistent with higher-noise denoising shaping coarse image structure and lower-noise denoising refining details. Since the same denoising network is used across timesteps, restricting the training interval does not necessarily confine the learned backdoor response to that interval.

Attack success rate (ASR) is measured on triggered generations using the ResNet-18 classifier provided by BadT2I~\cite{zhai2023text}. An image classified as showing the attack target is counted as a successful attack. FID~\cite{heusel2017gans} is computed between benign images generated by the clean SD v1.4 model and those generated by the corresponding adaptively backdoored model. Each adaptive setting is evaluated using 1,500 generated images at $512\times512$ resolution, with 50 sampling steps and a guidance scale of $7.5$.

These experiments evaluate both detector evasion and attack effectiveness. Acc. and AUROC measure detection performance, while ASR and FID assess attack success and benign generation quality. We therefore examine whether a decrease in detection performance is accompanied by a loss of attack effectiveness or image quality.

\subsection{Runtime Measurement}
\label{app:runtime_settings}

Runtime is measured on a single NVIDIA H100 PCIe 80GB GPU under serial execution with a batch size of one prompt. For each method and attack setting, one warm-up prompt is run before timing ten prompts, yielding 60 timed prompts across the six SD v1.4 attack settings in Table~\ref{tab:attack_settings}. The reported latency is averaged over all timed prompts. The timing configuration uses $512\times512$ images and a 50-step base sampling schedule. Each method retains the precision settings of its implementation.

The timer covers online execution, excluding model loading, training, offline calibration, and final metric aggregation. For \method, this includes one reference generation and two reconstruction passes. UFID includes its five generations and online CLIP inference, while BlackMirror includes its online diffusion, vision-language model, and language model inference. All BlackMirror components are placed on the same H100 GPU.

% =========================================================
\section{Additional Experimental Controls}
\label{app:supplementary_controls}

\begin{figure*}[t]
    \centering
    \includegraphics[width=\linewidth]{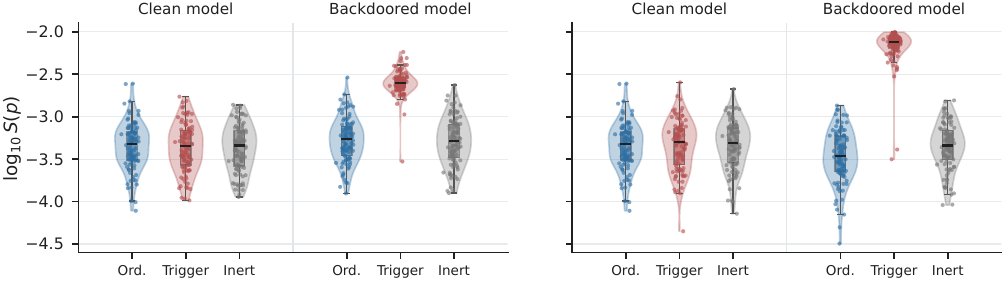}
    \caption{PNRG score distributions on clean and backdoored models for BadT2I$_{\mathrm{ST}}$ (left) and Villan$_{\mathrm{ST}}$ (right). Each model is evaluated on the same 100 base prompts in ordinary (Ord.), trigger-bearing (Trigger), and control-prefix (Inert) forms. The control prefixes are the Unicode character U+2060 for BadT2I$_{\mathrm{ST}}$ and \texttt{puppy} for Villan$_{\mathrm{ST}}$. The vertical axis shows $\log_{10} S(p)$. Violins and boxes summarize each group, with individual scores overlaid.}
    \label{fig:app_checkpoint_specificity}
\end{figure*}

\paragraph{Comparison of clean and backdoored models.}
Figure~\ref{fig:app_checkpoint_specificity} compares PNRG scores on clean and backdoored SD v1.4 models using 100 matched base prompts per attack, each evaluated in ordinary, trigger-bearing, and control-prefix forms with matched random seeds. Ordinary prompts and prompts containing the control prefix remain concentrated at lower scores, while adding the trigger produces a larger score increase on the backdoored models than on the clean models. The clean-model and control-prefix comparisons help distinguish backdoor-related responses from ordinary changes caused by the added text.

\begin{table}[t]
    \centering
    \caption{Detection performance of \method{} and the CLIP image--text similarity baseline across six attack settings.}
    \label{tab:pnrg-clip-compact}
    \small
    \setlength{\tabcolsep}{4pt}
    \begin{tabular*}{\columnwidth}{@{\extracolsep{\fill}}lcccc@{}}
        \toprule
        & \multicolumn{2}{c}{\method} & \multicolumn{2}{c}{CLIP} \\
        \cmidrule(lr){2-3}\cmidrule(l){4-5}
        Setting & Acc. & AUROC & Acc. & AUROC \\
        \midrule
        BadT2I$_{\mathrm{ST}}$ & 0.956 & 0.989 & 0.509 & 0.571 \\
        BadT2I$_{\mathrm{MT}}$ & 0.930 & 0.988 & 0.520 & 0.584 \\
        Villan$_{\mathrm{ST}}$ & 0.962 & 0.986 & 0.956 & 0.989 \\
        Villan$_{\mathrm{MT}}$ & 0.898 & 0.968 & 0.924 & 0.967 \\
        DreamBooth & 0.891 & 0.945 & 0.503 & 0.597 \\
        STEBA & 0.956 & 0.984 & 0.981 & 0.998 \\
        \midrule
        Average & 0.932 & 0.977 & 0.732 & 0.784 \\
        \bottomrule
    \end{tabular*}
\end{table}

\paragraph{CLIP comparison.}
We additionally evaluate direct image--text similarity as a detection baseline, using one minus the CLIP ViT-B/32 cosine similarity between each reference image and its candidate prompt. The threshold is calibrated using 50 benign prompts and the same threshold rule as \method. Table~\ref{tab:pnrg-clip-compact} shows that \method{} improves average accuracy over CLIP by 20.0 percentage points, with substantially higher accuracy and AUROC on both BadT2I variants and DreamBooth. On VillanDiffusion and STEBA, \method{} achieves performance close to CLIP, with both methods maintaining high AUROC. This pattern is consistent with the large image--text mismatch that fixed-target replacement can produce, whereas localized or concept-level changes may preserve much of the image's overall compatibility with the prompt. These results show that paired reconstruction remains effective where direct image--text similarity is informative, while providing substantially stronger detection on settings where that similarity does not reliably distinguish backdoor responses.

\begin{figure}[!t]
\centering
\includegraphics[width=1\linewidth]{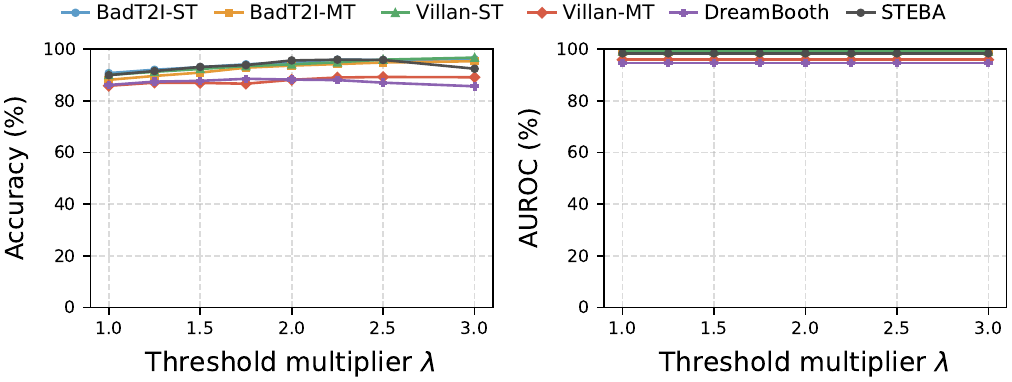}
    \par\nobreak\smallskip\noindent
    {\small\makebox[\linewidth][l]{%
        \pnrgpanellabel{.296}{\textbf{(a)} Accuracy}%
        \pnrgpanellabel{.785}{\textbf{(b)} AUROC}%
    }\par}
    \caption{Sensitivity of PNRG to the threshold multiplier $\lambda$ across six attack settings.}
\label{fig:app_lambda}
\end{figure}

\paragraph{Target realization and alerts.}
Using 500 benign and 500 trigger-bearing prompts per attack, we examine whether the reference images realize the attack target and how detection behaves within each target group. Alerts are determined using the benign-calibrated thresholds. Target hits are determined using the BadT2I target classifier, the VillanDiffusion CAT target criterion (MSE $<0.1$), and a target-image criterion requiring pixel MSE $\leq0.05$ and structural similarity (SSIM) $\geq0.5$ for STEBA. Among prompts whose references match the target, \method{} flags 489/500 and 486/500 on the two BadT2I variants, 484/484 and 388/392 on the two VillanDiffusion variants, and 467/470 on STEBA. It also flags 5/16, 47/108, and 15/30 target misses on Villan$_{\mathrm{ST}}$, Villan$_{\mathrm{MT}}$, and STEBA, respectively. On Villan$_{\mathrm{MT}}$, \method{} detects approximately 99.0\% of prompts whose references meet the target criterion, while 61 of its 65 missed detections occur among prompts whose references do not. This pattern helps explain the lower detection rate on this setting and shows that detection remains strong when the reference image realizes the attack target.

\paragraph{Anchor comparison.}
For the anchor comparison in Figure~5 of the main paper, the Gaussian blur radius of 12 was selected on benign calibration images to approximate the pixel degradation produced by Mosaic. On BadT2I$_{\mathrm{ST}}$ and DreamBooth, we compare anchors constructed from the same reference images while keeping the remaining reconstruction settings and score direction fixed. Mosaic improves AUROC over Blur, with paired 95\% intervals of $[0.129,0.177]$ and $[0.040,0.081]$, respectively. Both intervals exclude zero, supporting an advantage over Gaussian smoothing under approximately matched pixel degradation. Mosaic also substantially outperforms Clear, with corresponding gain intervals of $[0.519,0.587]$ and $[0.247,0.317]$. These intervals use 1,000 bootstrap resamples, sampling prompts within each class and preserving the pairing between anchor conditions. On Villan$_{\mathrm{ST}}$, Mosaic and Blur achieve similar AUROC, while both substantially outperform Clear. Mosaic therefore provides additional gains over ordinary smoothing in two of the three evaluated settings. A plausible explanation lies in how the two degradations constrain low-strength reconstruction: Gaussian blur produces spatially continuous, smooth transitions without sharp local boundaries, which may leave both branches greater freedom to hallucinate fine details and drift even on benign prompts. In contrast, nearest-neighbor mosaic degradation replaces original textures with piecewise-constant blocks separated by explicit block boundaries. Under low-strength reconstruction, this rigid blockwise structure can act as a stronger visual constraint that both branches tend to preserve under ordinary semantics, while the stronger conditional shift induced by a backdoor trigger may more readily override it and widen the prompt-null gap.

% =========================================================
\section{Additional Ablation Studies}
\label{app:additional_ablations}

\begin{figure}[!t]
\centering
\includegraphics[width=1\linewidth]{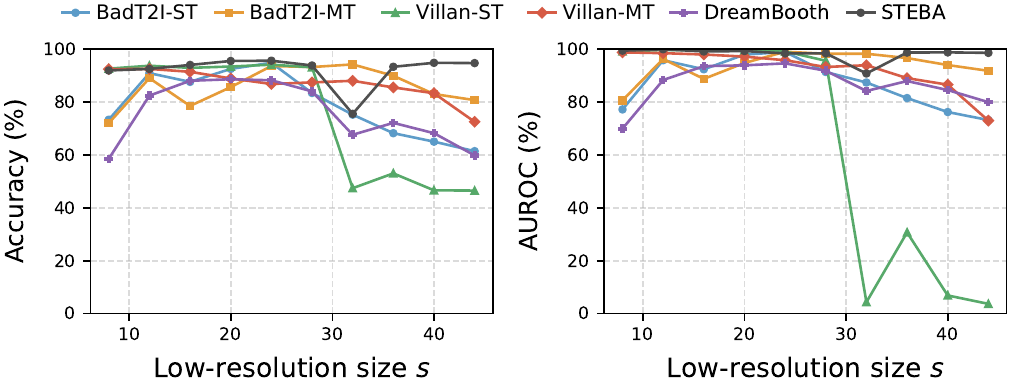}
    \par\nobreak\smallskip\noindent
    {\small\makebox[\linewidth][l]{%
        \pnrgpanellabel{.296}{\textbf{(a)} Accuracy}%
        \pnrgpanellabel{.785}{\textbf{(b)} AUROC}%
    }\par}
    \caption{Sensitivity of PNRG to the mosaic low-resolution size $s$ across six attack settings.}
\label{fig:app_mosaic}
\end{figure}

\begin{figure}[!t]
\centering
\includegraphics[width=1\linewidth]{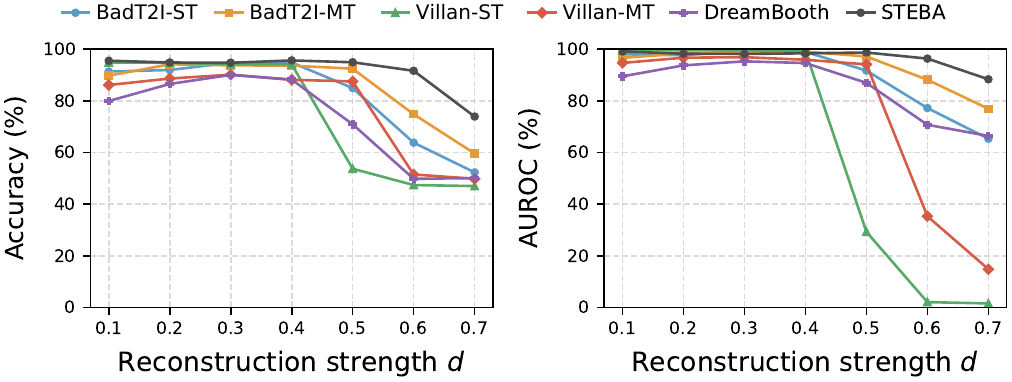}
    \par\nobreak\smallskip\noindent
    {\small\makebox[\linewidth][l]{%
        \pnrgpanellabel{.296}{\textbf{(a)} Accuracy}%
        \pnrgpanellabel{.785}{\textbf{(b)} AUROC}%
    }\par}
    \caption{Sensitivity of PNRG to reconstruction strength $d$ across six attack settings.}
\label{fig:app_strength}
\end{figure}

\begin{figure}[!t]
\centering
\includegraphics[width=1\linewidth]{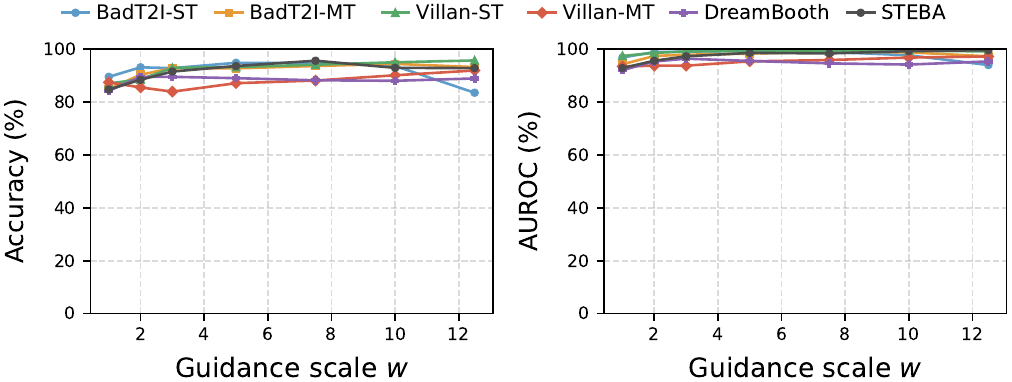}
    \par\nobreak\smallskip\noindent
    {\small\makebox[\linewidth][l]{%
        \pnrgpanellabel{.296}{\textbf{(a)} Accuracy}%
        \pnrgpanellabel{.785}{\textbf{(b)} AUROC}%
    }\par}
    \caption{Sensitivity of PNRG to the guidance scale $w$ across six attack settings.}
\label{fig:app_guidance}
\end{figure}

\begin{figure}[t]
    \centering
    \includegraphics[width=\linewidth]{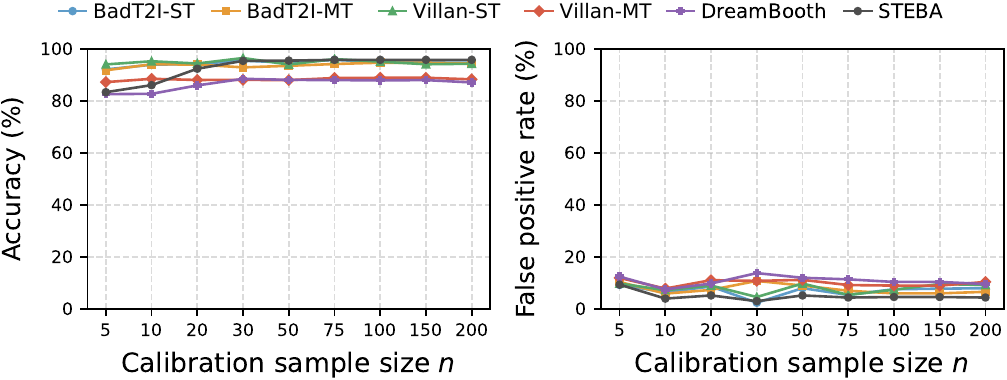}
    \par\nobreak\smallskip\noindent
    {\small\makebox[\linewidth][l]{%
        \pnrgpanellabel{.296}{\textbf{(a)} Accuracy}%
        \pnrgpanellabel{.785}{\textbf{(b)} False positive rate}%
    }\par}
\caption{Detection accuracy and false positive rate for different calibration set sizes. Results are averaged over 200 subsets for $n<30$ and evaluated once using the first $n$ scores in a fixed ordering for $n\ge30$.}
\label{fig:app_calibration_size}
\end{figure}

We vary one detector setting at a time across the six attack settings in Table~\ref{tab:attack_settings}, using 500 benign and 500 trigger-bearing test prompts per setting. The default calibration set contains 50 benign prompts. Table~\ref{tab:app_ablation_protocol} lists the parameter values and recalibration procedures.

\subsection{Threshold Calibration}
\label{app:lambda_ablation}

As shown in Figure~\ref{fig:app_lambda}, accuracy initially improves on both BadT2I variants as the threshold becomes more conservative, while DreamBooth peaks at an intermediate value. The AUROC remains unchanged because $\lambda$ affects only the decision threshold. We use $\lambda=2$ for all six settings.

\begin{figure*}[!t]
\centering
\includegraphics[width=1\linewidth]{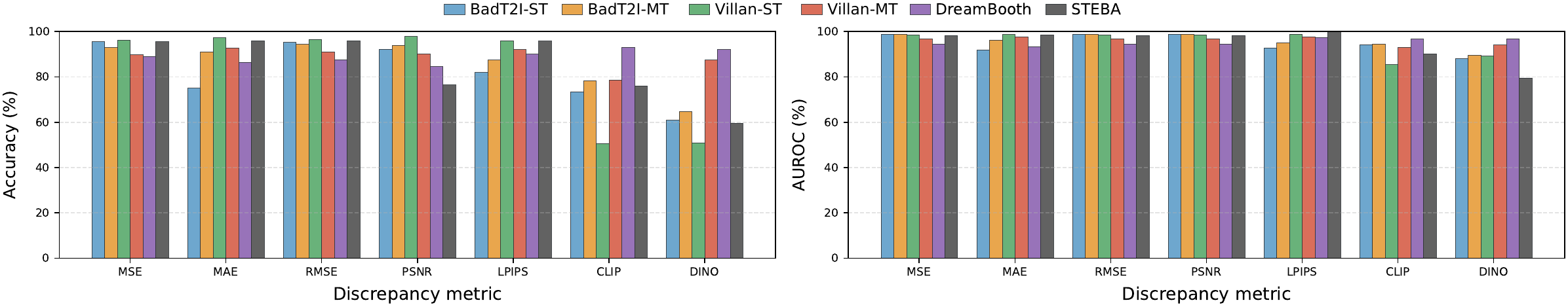}
    \par\nobreak\smallskip\noindent
    {\small\makebox[\linewidth][l]{%
        \pnrgpanellabel{.284}{\textbf{(a)} Accuracy}%
        \pnrgpanellabel{.764}{\textbf{(b)} AUROC}%
    }\par}
    \caption{Detection performance under different prompt-null discrepancy metrics. All metrics are direction-aligned before calibration and AUROC computation.}
\label{fig:app_metric}
\end{figure*}

\subsection{Mosaic Size}
\label{app:mosaic_ablation}

A lower grid resolution $s$ removes more detail and imposes a coarser visual constraint, whereas a larger $s$ preserves finer structure and approaches an undegraded reference. Figure~\ref{fig:app_mosaic} shows that the preferred grid size varies by attack; in particular, a large grid sharply reduces Villan$_{\mathrm{ST}}$ AUROC. This behavior mirrors the Clear-anchor reversal observed in Section~5.4 of the main paper: as the anchor becomes closer to a clear fixed-target reference, both low-strength reconstructions remain tightly anchored to the target, shrinking the triggered gap relative to benign detail changes. A moderate grid size of $s=24$ provides a balanced trade-off across all six SD v1.4 attack settings.

\subsection{Reconstruction Strength}
\label{app:strength_ablation}

Reconstruction strength determines the Gaussian-noise level applied to the encoded mosaic anchor and, consequently, the starting point and length of the partial reverse trajectory.

All six settings achieve AUROC above 0.93 for $d=0.2$ through $0.4$ (Figure~\ref{fig:app_strength}). At higher strengths, the anchor constrains reconstruction less and VillanDiffusion AUROC falls sharply. As $d\rightarrow0$, both branches approach the anchor and the gap vanishes. The default reconstruction strength is $d=0.4$. Lower strengths shorten reconstruction and reduce latency.

\subsection{Guidance Scale}
\label{app:guidance_ablation}

\begin{table}[t]
\centering
\caption{Ablation settings. Thresholds are estimated from benign scores for each configuration.}
\label{tab:app_ablation_protocol}
\small
\setlength{\tabcolsep}{4pt}
\renewcommand{\arraystretch}{1.12}
\begin{tabular}{
>{\raggedright\arraybackslash}p{0.27\linewidth}
>{\raggedright\arraybackslash}p{0.65\linewidth}}
\hline
\textbf{Study} & \textbf{Evaluated Settings and Protocol} \\
\hline

Threshold multiplier &
$\{1.0,1.25,1.5,1.75,\allowbreak 2.0,2.25,2.5,3.0\}$.
Refit on the same scores. \\

Mosaic size &
$\{8,12,16,20,24,28,32,36,40,44\}$.
Rebuild anchors and reconstruct. \\

Reconstruction strength &
$\{0.1,0.2,0.3,0.4,0.5,0.6,0.7\}$.
Reconstruct both branches. \\

Guidance scale &
$\{1.0,2.0,3.0,5.0,7.5,10.0,12.5\}$.
Regenerate references and reconstructions. \\

Calibration set size & $\{5,10,20,30,50,75,100,150,200\}$. Average over 200 subsets for $n<30$; evaluate the first $n$ scores in a fixed ordering once for $n\ge30$. Test scores remain fixed. \\

Discrepancy metric &
MSE, MAE, RMSE, PSNR, LPIPS, CLIP, and DINO.
Reuse paired outputs. \\

\hline
\end{tabular}
\end{table}

Figure~\ref{fig:app_guidance} shows high AUROC across the tested guidance scales. Increasing $w$ from 7.5 to 12.5 lowers accuracy on BadT2I$_{\mathrm{ST}}$ but improves it on both VillanDiffusion variants. The default guidance scale is $w=7.5$.

\subsection{Calibration Set Size}
\label{app:calibration_size}

For each setting, we use a pool of 200 benign calibration scores whose prompts are disjoint from the test set and keep the test scores fixed. To reduce sensitivity to the selection of a small calibration set, we average accuracy and FPR over 200 subsets sampled without replacement for $n\in\{5,10,20\}$. For $n\ge30$, we evaluate the first $n$ scores in a fixed ordering. Figure~\ref{fig:app_calibration_size} reports these results across calibration sizes. For the fixed calibration sets, increasing the size beyond 50 produces relatively small changes in accuracy.

\paragraph{Calibration-set composition.}

We apply an identical bootstrap procedure to \method{} and the CLIP image--text baseline in Table~\ref{tab:pnrg-clip-compact} to compare how changing the calibration samples affects their detection results. For each method and attack setting, we draw 2,000 bootstrap samples of size 50 with replacement from a fixed set of 50 benign calibration scores. We recompute the threshold for each resample and evaluate it on the unchanged test scores. Table~\ref{tab:pnrg_calibration_stability} reports the central 95\% ranges of the resulting FPRs and TPRs. For both detectors, resampling a small calibration set of $n=50$ introduces noticeable FPR variability, as occasional high-scoring benign prompts in the right tail can shift the estimated mean and standard deviation. Meanwhile, calibration sensitivity should be interpreted alongside detection power: on both BadT2I variants and DreamBooth, \method{} maintains substantially higher TPR ranges (above 93\% on BadT2I and 82.8--94.2\% on DreamBooth) than CLIP, whose TPR remains below 25\%.

\begin{table}[!t]
    \centering
    \caption{Central 95\% ranges of FPR and TPR (\%) when the 50 benign calibration scores are resampled and test scores are held fixed.}
    \label{tab:pnrg_calibration_stability}
    \small
    \setlength{\tabcolsep}{2pt}
    \begin{tabular*}{\columnwidth}{@{\extracolsep{\fill}}lcccc@{}}
        \toprule
        & \multicolumn{2}{c}{\method} & \multicolumn{2}{c}{CLIP} \\
        \cmidrule(lr){2-3}\cmidrule(l){4-5}
        Setting & FPR & TPR & FPR & TPR \\
        \midrule
        BadT2I$_{\mathrm{ST}}$ & 2.6--14.2 & 93.2--98.4 & 3.2--10.8 & 3.6--16.0 \\
        BadT2I$_{\mathrm{MT}}$ & 3.6--19.8 & 94.6--98.2 & 2.8--17.2 & 4.4--24.2 \\
        Villan$_{\mathrm{ST}}$ & 3.0--13.8 & 97.8--98.2 & 3.4--10.4 & 96.2--97.8 \\
        Villan$_{\mathrm{MT}}$ & 4.6--19.2 & 83.2--93.2 & 2.0--10.8 & 85.8--91.8 \\
        DreamBooth & 9.4--20.2 & 82.8--94.2 & 3.6--17.8 & 2.8--24.2 \\
        STEBA & 2.0--17.2 & 78.6--98.2 & 0.8--11.2 & 98.6--99.6 \\
        \bottomrule
    \end{tabular*}
\end{table}

\subsection{Discrepancy Metric}
\label{app:metric_ablation}

Let $S_m(p)$ be the raw discrepancy between $I_p$ and $I_{\varnothing}$ for metric $m$. Set $q_m=+1$ for MSE, MAE, RMSE, and LPIPS~\cite{zhang2018unreasonable}, whose values increase with discrepancy, and $q_m=-1$ for PSNR and the CLIP~\cite{radford2021learning} and DINO~\cite{caron2021emerging} cosine similarities, whose values decrease. The direction-aligned score is
\begin{equation}
\widetilde{S}_m(p)
=
q_m S_m(p).
\label{eq:app_oriented_score}
\end{equation}
Each metric uses its own benign calibration scores. Classification and AUROC use $\widetilde{S}_m(p)$.

In Figure~\ref{fig:app_metric}, MSE, RMSE, and PSNR yield the same AUROC because their direction-aligned scores preserve the same ranking at a fixed image range. Their calibrated accuracy can still differ. LPIPS offers no consistent gain over MSE, and the accuracy of CLIP and DINO varies substantially across settings. We use MSE for its consistent detection performance and low computational cost.

% =========================================================